\documentclass{matchingpreprint}

\usepackage{amsmath,amsfonts,bm}

\def\eqref#1{equation~\ref{#1}}

\newcommand{\E}{\mathbb{E}}
\newcommand{\KL}{D_{\mathrm{KL}}}
\newcommand{\Var}{\mathrm{Var}}

\usepackage{float}
\usepackage{wrapfig}
\usepackage{enumitem}
\definecolor{coxhighlight}{HTML}{F5E9DB}
\definecolor{coxaccent}{HTML}{935D37}
\definecolor{coxgroupone}{HTML}{FBF5ED}
\definecolor{coxgrouptwo}{HTML}{EAD7C1}
\definecolor{coxgroupthree}{HTML}{F2E6D7}
\newcommand{\coxmethod}{\textcolor{coxaccent}{\textbf{Cox-OPD} (ours)}}
\newcommand{\resultheading}[1]{\textcolor{coxaccent}{\textbf{#1}}}
\newcommand{\resulttablestyle}{%
  \color{black}\arrayrulecolor{black}%
  \setlength{\heavyrulewidth}{0.65pt}%
  \setlength{\lightrulewidth}{0.25pt}%
  \setlength{\cmidrulewidth}{0.25pt}%
}
\definecolor{figraw}{HTML}{AA8D73}
\definecolor{figcox}{HTML}{A55F32}
\definecolor{figdflash}{HTML}{B0A38B}

\usepackage{algorithm}
\usepackage{algpseudocode}

\theoremstyle{plain}

\newtheorem{proposition}{Proposition}
\newtheorem{corollary}{Corollary}
\theoremstyle{definition}
\newtheorem{definition}{Definition}
\theoremstyle{remark}
\newtheorem{remark}{Remark}

\newcommand{\TV}{\operatorname{TV}}
\newcommand{\sg}{\operatorname{sg}}

\title{\texorpdfstring{Match While Alive:\\{\fontsize{20}{24}\selectfont A Survival View of \mbox{On-Policy} Trajectory Distillation}}{Match While Alive: A Survival View of On-Policy Trajectory Distillation}}

\author{%
  \bfseries Xinyang Liu$^{1,3}$ \quad Tiansheng Wen$^{2}$ \quad
  Zhengyuan Yang$^{3}$ \quad Zhendong Wang$^{3}$ \\
  \bfseries Lijuan Wang$^{3}$ \quad Pan Li$^{2}$ \quad Mingyuan Zhou$^{1,3}$ \\
  \normalfont\small $^{1}$University of Texas at Austin \quad
  $^{2}$Georgia Institute of Technology \quad $^{3}$Microsoft
}
\hypersetup{pdfauthor={Xinyang Liu, Tiansheng Wen, Zhengyuan Yang, Zhendong Wang, Lijuan Wang, Pan Li, Mingyuan Zhou}}

\makeatletter
\patchcmd{\@maketitle}{\raggedright\fontsize{24}{28}}
  {\centering\fontsize{24}{28}}{}{
  \PackageError{matchingpreprint}{Could not center the manuscript title}{Check the title layout in matchingpreprint.cls}}
\makeatother
\date{September 23, 2026}
\preprintabstract{\begin{abstract}
On-policy distillation (OPD) brings teacher supervision to student-generated prefixes,
but its continued availability does not ensure that it remains equally relevant along each
trajectory. Our analysis reveals differences in teacher recoverability across trajectories,
while vanilla OPD treats teacher matching as an uninterrupted process along every rollout.
We therefore formulate on-policy trajectory distillation as a \textbf{survival problem} with a
\textbf{latent lifetime} for teacher matching. Marginalizing over the latent alive state converts the
truncated matching objective into a survival-weighted formulation. This connects trajectory-level
credit assignment to hazard modeling, with vanilla OPD recovered as the zero-hazard case.
This framework admits a simple realization (\textbf{Cox-OPD}) based on a Cox proportional hazards
model that combines a baseline hazard over prefix depth with observable student-teacher deviation.
The accumulated hazard defines a trajectory-specific survival profile, allowing prefix
history to shape how matching credit evolves along the rollout.
Empirically, these weights reflect variation in independently measured teacher
recoverability, and experiments on mathematical reasoning and code generation show gains
in both single- and multi-teacher settings. Across all six single-teacher pairs,
this survival-based extension improves average performance over vanilla OPD by 1.43 points
on average, with 4B students gaining 2.13 points on average
across four math benchmarks and both teacher settings. Ablations further highlight
how the survival formulation structures the trade-off between credit horizon and
trajectory separation.
\end{abstract}
}
\preprintlogo[0.75cm]{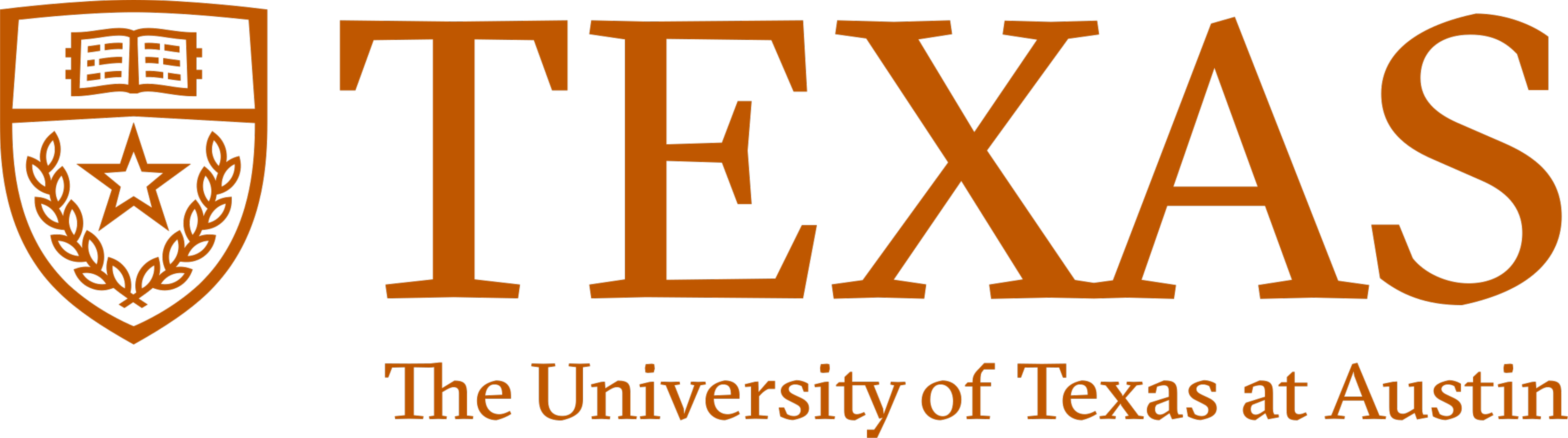}
\preprintproject[{%
  \vphantom{\faNewspaper}\raisebox{-0.17em}[0pt][0pt]{\includegraphics[height=1.05em]{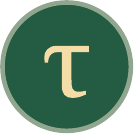}}%
}]{https://xinyangatk.github.io/blog/trajectory-matching-while-alive/}
\preprintcode{https://github.com/xinyangATK/TrajMatchingAlive}

\begin{document}
\maketitle
\begin{figure}[t]
\centering
\captionsetup{font=normalsize}
\captionsetup[subfigure]{font=small,justification=centering}
\makebox[\textwidth][c]{%
\begin{subfigure}[t]{0.333\textwidth}
\includegraphics[width=\linewidth]{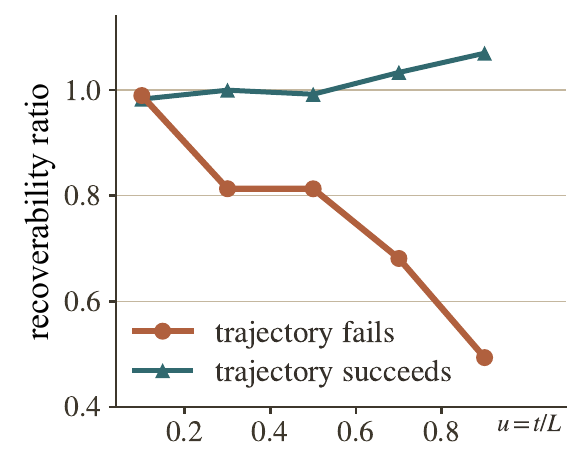}
\caption{Recoverability by final outcome}\label{fig:f1a}
\end{subfigure}%
\begin{subfigure}[t]{0.333\textwidth}
\includegraphics[width=\linewidth]{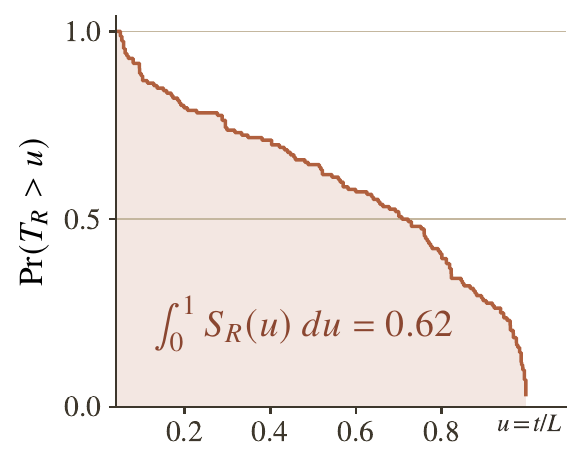}
\caption{Kaplan-Meier survival curve}\label{fig:f1b}
\end{subfigure}%
\begin{subfigure}[t]{0.333\textwidth}
\includegraphics[width=\linewidth]{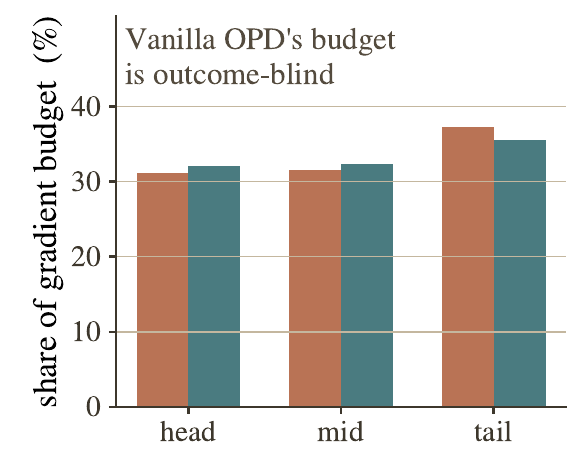}
\caption{Gradient budget by position}\label{fig:f1c}
\end{subfigure}%
}
\caption{\textbf{Teacher recoverability motivates a trajectory-dependent matching lifetime,
while vanilla on-policy distillation (OPD) does not adapt its credit allocation
accordingly.}
\textbf{(a)} At relative depth $u=t/L$, let $R^S(u)$ and $R^T(u)$ denote the
teacher's continuation accuracy from student and teacher prefixes of the same
prompt, matched at the same relative depth within their respective rollouts.
The ratio $R^S(u)/R^T(u)$ separates sharply by final outcome, reaching $0.49$ on failing trajectories and
$1.07$ on successful ones near the end.
\textbf{(b)} Among failing rollouts that reach $R^S(u)\le0.25$, let $T_R$
denote the first relative depth of this crossing. The Kaplan-Meier curve
$S_R(u)=\Pr(T_R>u)$ summarizes this subset, with mean normalized first-crossing
time $\int_0^1 S_R(u)\,du=0.62$. This diagnostic motivates the latent matching
lifetime $\tau$ without measuring or estimating it.
\textbf{(c)} Using $\sum_t|\ell_t|$ as a gradient-budget proxy, with $\ell_t$ the
sampled-token student--teacher log-ratio, vanilla OPD's positional budget shares
differ by at most $1.8$ points across outcomes, showing that
its credit allocation remains nearly outcome-blind.}
\label{fig:survival-motivation}
\end{figure}

\section{Introduction}

\begingroup
\setlength{\parskip}{3pt}
Each token generated by an autoregressive model shapes the context for the next prediction and can influence the trajectory well beyond the current step \citep{ross2011dagger}. On-policy distillation (OPD) brings this dependence into training by querying the teacher along the student's own rollouts. Teacher supervision is therefore evaluated on student-generated prefixes, reducing the mismatch between training and generation \citep{lin2020imitkd,agarwal2024gkd,gu2024minillm}. Although the teacher distribution remains available at every visited prefix, its value for matching may decline as deviations accumulate along the rollout \citep{li2026rethinkingopd,liu2026prefixfade,xie2026iwopd}.

Vanilla OPD overlooks this distinction and treats every visited prefix as part of one uninterrupted matching process. We validate this intuition through recoverability, the teacher's continuation accuracy $R^S(u)$ from a student prefix at relative depth $u$. After normalization by accuracy $R^T(u)$ from matched teacher prefixes, recoverability stays stable on successful trajectories but declines on failing ones as generation proceeds (Figure~\ref{fig:f1a}). Among failing rollouts that reach low recoverability, the Kaplan-Meier curve\footnote{The Kaplan--Meier curve is a nonparametric estimate of the survival function, which here gives the probability that a rollout has not yet reached low recoverability.} \citep{kaplan1958nonparametric} of first-crossing times shows that this can occur with a substantial suffix remaining (Figure~\ref{fig:f1b}). Under vanilla OPD, a proxy for credit allocation shows nearly identical positional shares across outcome groups (Figure~\ref{fig:f1c}). These observations suggest a trajectory-dependent lifetime of teacher matching that vanilla OPD does not explicitly model.

Recoverability provides an empirical diagnostic of the matching horizon, but measuring it throughout training requires additional teacher continuations. We therefore formulate OPD as a \emph{survival problem} with a \emph{latent lifetime} for teacher matching along each student-generated trajectory. We specify the lifetime distribution through per-step hazards that quantify the risk of matching ending at each step \citep{andersen1993statistical}. Marginalizing this lifetime weights each prefix's matching loss by its modeled survival probability, with accumulated hazard carrying earlier evidence into later credit assignment. We instantiate this framework with a Cox proportional hazards model \citep{cox1972regression} that combines a depth-dependent baseline with local student--teacher deviation from cached rollout scores. Across math and code, our survival-based extension of OPD consistently improves overall average performance over baselines. Our contributions are:

\begin{enumerate}[leftmargin=*,itemsep=1pt,topsep=2pt,parsep=0pt,partopsep=0pt]
    \item We formulate on-policy trajectory distillation as a latent survival problem where hazards define a matching lifetime distribution for each rollout, while zero hazard recovers vanilla OPD (\S\ref{sec:background:survival}).
    \item Our Cox weights separate depth-dependent baseline and deviation-dependent risks, with a length-independent bound on each deviation's cumulative influence on suffix log-weights (\S\ref{sec:method}).
    \item We gain an average of $1.43$ points over OPD across six single-teacher pairs and improve both multi-teacher domains at all three student scales. Teacher-continuation evaluations show that survival weights track recoverability beyond position alone, while analyses and ablations reveal self-annealing and the trade-off between trajectory separation and credit horizon (\S\S\ref{sec:method}--\ref{sec:experiments}).
\end{enumerate}
\par\endgroup

\section{Preliminaries}
\label{sec:background:prelim}

\begingroup
\setlength{\abovedisplayskip}{4pt plus2pt minus2pt}
\setlength{\belowdisplayskip}{4pt plus2pt minus2pt}
Let $x$ be a prompt and $y=(y_1,\dots,y_L)$ a response generated autoregressively, with $s_t=(x,y_{<t})$ the context at position $t$. We write $\pi_\theta$ for the trainable student, $\pi_T$ for the fixed teacher, and $\pi_0$ for the frozen snapshot of the student that generates the rollouts of the current training iteration ($\pi_0\!\leftarrow\!\pi_\theta$). On-policy distillation (OPD) samples $y\sim\pi_0(\cdot\mid x)$ and minimizes the token-level reverse KL to the teacher on these rollouts,
\begin{equation}
\label{eq:opd-objective}
\min_\theta\;\; \E_{y\sim\pi_0(\cdot\mid x)}\Big[\sum_{t=1}^{L}\KL\big(\pi_\theta(\cdot\mid s_t)\,\big\|\,\pi_T(\cdot\mid s_t)\big)\Big].
\end{equation}
Given a sampled rollout $y$, the score at position $t$ is the log-ratio
\begin{equation}
\label{eq:ell}
\ell_t \;=\; \log\pi_0(y_t\mid s_t)-\log\pi_T(y_t\mid s_t),
\end{equation}
whose expectation under $y_t\sim\pi_0(\cdot\mid s_t)$ is the token-level reverse KL, and $\theta$ is updated with the standard clipped policy-gradient surrogate on the ratio $\rho_t(\theta)=\pi_\theta(y_t\mid s_t)/\pi_0(y_t\mid s_t)$,
\begin{equation}
\label{eq:ppo}
\mathcal{L}(\theta)\;=\;-\,\E\Big[\sum_{t=1}^{L}\min\big(\rho_t(\theta)\,\hat A_t,\;\operatorname{clip}(\rho_t(\theta),1-\epsilon,1+\epsilon)\,\hat A_t\big)\Big],
\end{equation}
  with the unweighted advantage $\hat A_t=-\ell_t$ for vanilla OPD. Both log-probabilities in \eqref{eq:ell} are computed once per rollout batch and cached. However, \eqref{eq:opd-objective} implicitly treats teacher matching as surviving the full rollout, assigning unit weight to every visited context regardless of accumulated deviation. This motivates viewing trajectory distillation through a survival lens, with a trajectory-dependent lifetime for teacher matching.
\par\endgroup

\section{Trajectory distillation as a survival problem}
\label{sec:background:survival}

\paragraph{On-policy training observes the trajectories at risk}
\begingroup
We model matching failure as a latent event, using teacher-continuation recoverability as an empirical diagnostic. Figure~\ref{fig:f1a} compares teacher continuation accuracy after student and teacher prefixes of the same prompt, matched at the same relative depth. On-policy training directly observes the current student's trajectories at risk of this failure. Each sampled trajectory is observed through its realized length, while the student and teacher score every sampled token from the same prompt and evolving context. OPD therefore records the complete sequence of local evidence along each realized rollout, from which a latent matching lifetime can be modeled.
\endgroup

\begingroup
\paragraph{A latent matching lifetime}
Given the prompt $x$ and for $t\ge1$, let $\pi_0^{<t}$ and $\pi_T^{<t}$ denote
the distributions over $y_{<t}$ induced by $\pi_0$ and $\pi_T$,
respectively. For any divergence $D$ satisfying the data-processing
inequality, $D(\pi_0^{<t}\,\|\,\pi_T^{<t})$ is non-decreasing with $t$.
Prefix length thus provides a natural discrete clock, but this
population-level separation does not identify a failure event along an
individual trajectory. We therefore treat the matching lifetime as latent
and model its per-step hazards along each realized trajectory.
\endgroup

\begin{definition}[Lifetime model]\label{def:lifetime}
A \emph{lifetime model} defines a discrete-time distribution for the latent matching lifetime $\tau$ along each realized trajectory $y$ of length $L$. Matching remains alive at position $t$ when $\tau\ge t$. Its per-step hazards $h_k=h_k(L,x,y_{\le k})\in[0,1]$ specify the survival function $S(t\mid y)=\Pr(\tau>t\mid y)=\prod_{k\le t}(1-h_k)$ for $0\le t<L$, with $S(0\mid y)=1$. The survival weight at position $t$ is
\begingroup
\begin{equation}
\label{eq:survival}
w_t \;=\; S(t-1\mid y)\;=\;\Pr(\tau\ge t\mid y)\;=\;\prod_{k<t}(1-h_k),
\qquad w_1=1 .
\end{equation}
\endgroup
For a fixed realized length $L$, $w_t$ depends only on the hazards accumulated before position $t$.
\end{definition}

\paragraph{Distilling while alive}
The latent lifetime $\tau$ marks the point beyond which the evolving prefix is modeled as insufficiently teacher-relevant for full-strength distillation. Although the sampled trajectory continues, the survival view lets it contribute according to how long it remains alive under the chosen lifetime model, replacing \eqref{eq:opd-objective} by the truncated objective
\begin{equation}
\label{eq:truncated-objective}
\min_\theta\;\; \E_{y\sim\pi_0(\cdot\mid x)}\,\E_{\tau\mid y}\Big[\sum_{t=1}^{\min(\tau,L)}\KL\big(\pi_\theta(\cdot\mid s_t)\,\big\|\,\pi_T(\cdot\mid s_t)\big)\Big].
\end{equation}
Survival weighting retains student error states while scaling their credit by modeled survival, whose relation to recoverability is evaluated in Figure~\ref{fig:f2}.

\begin{proposition}[Truncation identity]\label{prop:truncation}
For a realized trajectory $y$ of length $L$, let $(a_t)_{t=1}^L$ be any
per-token scores determined by $y$. Then every lifetime model satisfies
$\E_\tau\big[\sum_{t=1}^{\min(\tau,L)}a_t\,\big|\,y\big]=\sum_{t=1}^L w_t\,a_t$.
\end{proposition}
\begin{proof}
Apply $\E_\tau[\cdot\mid y]$ to $\sum_{t=1}^{\min(\tau,L)}a_t=\sum_{t=1}^L\mathbf 1\{\tau\ge t\}\,a_t$ and use \eqref{eq:survival}.
\end{proof}

Proposition~\ref{prop:truncation} exactly converts the truncated KL objective in \eqref{eq:truncated-objective} into a survival-weighted KL objective. For training, we optimize the sampled clipped surrogate in \eqref{eq:ppo}, with advantages
\begin{equation}
\label{eq:weighted-adv}
\hat A_t\;=\;-\,\sg[w_t]\;\ell_t ,
\end{equation}
where $\sg[\cdot]$ denotes stop-gradient and $w_t$ is the survival probability induced by the chosen lifetime model. Because $w_t=\E[\mathbf 1\{\tau\ge t\}\mid y]$, the survival-weighted sum is the Rao-Blackwellization of its stochastically truncated counterpart. It therefore preserves the truncated objective in expectation while removing the conditional variance due to sampling $\tau$. Appendix~\ref{app:rao-blackwell} gives the corresponding variance decomposition, establishing survival weighting as a variance-reduced implementation of the same truncated objective.

\begingroup
Importantly, despite its multiplicative form, $w_t$ plays a different role from an importance ratio. Sampling remains under $\pi_0(\cdot\mid x)$, while $w_t=\E[\mathbf 1\{\tau\ge t\}\mid y]$ marginalizes the latent alive state. It therefore assigns credit along each trajectory according to the modeled survival of teacher matching rather than implementing a change of measure.

\begin{corollary}[Worst-case credit discrepancy]\label{cor:uniform-robustness}
Fix a lifetime model. Let $\mathcal Y=\sigma(x,y)$, $Z_t=\mathbf 1\{\tau\ge t\}$, and $w_t=\E[Z_t\mid\mathcal Y]$. For deterministic bounds $M_t\ge0$ satisfying $\E_y[\sum_{t=1}^{L}M_t]<\infty$, every $\mathcal Y$-measurable credit sequence $q_t\in[0,1]$ satisfies
\begin{equation}
\label{eq:uniform-robustness}
\sup_{|a_t|\le M_t}
\left|\E_{y,\tau}\!\left[\sum_{t=1}^{L}(q_t-Z_t)a_t\right]\right|
=\E_y\!\left[\sum_{t=1}^{L}M_t\,|q_t-w_t|\right],
\end{equation}
where the supremum ranges over all real-valued, $\mathcal Y$-measurable token-score sequences satisfying the bounds almost surely.
\end{corollary}
Survival weighting gives zero worst-case discrepancy under the chosen lifetime model, whose ability to capture teacher relevance depends on the hazard design. For vanilla OPD, this discrepancy equals $\E_y[\sum_{t=1}^{L}M_t(1-w_t)]$, the expected sum of token-score bounds beyond the modeled lifetime. The proof is given in Appendix~\ref{app:proof-uniform-robustness}.
\endgroup

\vspace{6pt}
\begin{remark}[Hazard timing in credit assignment]\label{rem:hazard-timing}
For a fixed realized length, the hazard $h_t$ first appears in $w_{t+1}=w_t(1-h_t)$ rather than $w_t$, so it leaves the credit at position $t$ unchanged and discounts only later positions.
\end{remark}

\paragraph{Credit assignment as hazard modeling}
Vanilla OPD is recovered as the degenerate hazard model $h\equiv0$, for which $w_t\equiv1$ and every context receives uniform credit. More generally, any positive, non-increasing credit sequence $w_t=w_t(L,x,y_{<t})$ with $w_1=1$ has a hazard representation $w_t=\prod_{k<t}(1-h_k)$ with $h_k=1-w_{k+1}/w_k$ for $k<L$.
Such credit sequences can therefore be specified through per-step hazards.
The hazards in turn define \eqref{eq:truncated-objective}, under which each trajectory is distilled for as long as it stays alive.
Section~\ref{sec:method} instantiates this view with the widely used Cox proportional-hazards model,
which separates a baseline risk profile from the relative risk induced by student-teacher deviation.

\section{Cox-OPD: survival weighting with proportional hazards}
\label{sec:method}

\paragraph{The observable deviation statistic}
Building on this survival view, we first identify an observable signal of local student-teacher deviation. The sampled-token log-ratio $\ell_t$ in \eqref{eq:ell}, already available during trajectory generation, yields the bounded statistic
\begin{equation}
\label{eq:deviation}
  \delta_t \;=\; (1-e^{-\ell_t})^+ \;=\; \Big(1-\frac{\pi_T(y_t\mid s_t)}{\pi_0(y_t\mid s_t)}\Big)^{\!+}\in[0,1],
  \qquad (z)^+=\max(z,0),
\end{equation}
which measures the fraction of the student's probability mass at the sampled token that the teacher does not cover. It is zero when the teacher covers the student's probability at that token ($\ell_t\le0$), positive when the student assigns it more mass than the teacher, and saturates at one when the teacher assigns it zero probability, yielding a bounded covariate with a direct probabilistic interpretation.\footnote{Under speculative verification, $\delta_t$ is the rejection probability of $y_t$, with conditional mean $\E_{y_t\sim\pi_0}[\delta_t\mid s_t]=\TV\big(\pi_0(\cdot\mid s_t),\pi_T(\cdot\mid s_t)\big)$. Appendix~\ref{app:deviation-identities} derives both identities.}

\begingroup
\begin{figure}[t]
\centering
\captionsetup{font=small,skip=3pt}
\captionsetup[subfigure]{font=small,skip=1pt}
\begin{subfigure}[b]{0.355\textwidth}
\centering
\includegraphics[width=\linewidth]{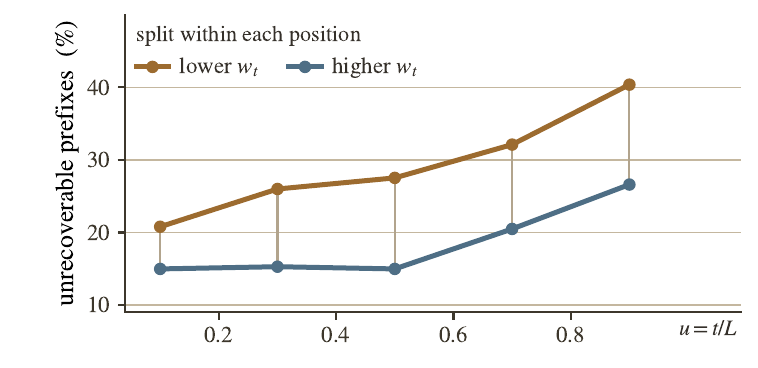}
\caption{Teacher unrecoverability by $w_t$}
\label{fig:f2a}
\end{subfigure}\hfill
\begin{subfigure}[b]{0.355\textwidth}
\centering
\includegraphics[width=\linewidth]{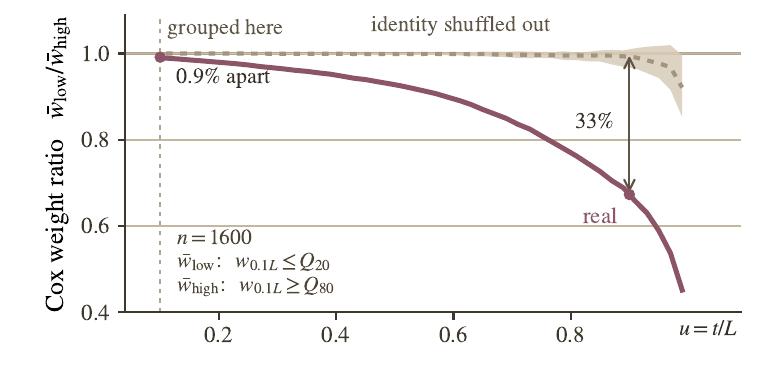}
\caption{Trajectory-specific separation}
\label{fig:f2b}
\end{subfigure}\hfill
\begin{subfigure}[b]{0.28\textwidth}
\centering
\includegraphics[width=\linewidth]{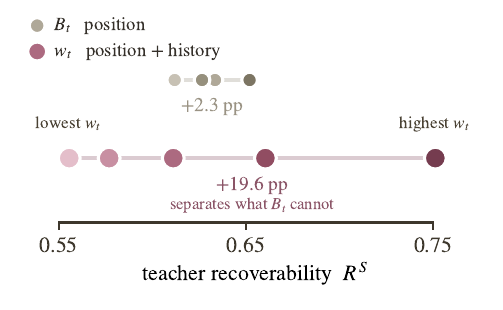}
\caption{Hazard accumulation}
\label{fig:f2c}
\end{subfigure}
\caption{\textbf{Modeled survival tracks teacher recoverability beyond position alone.}
\textbf{(a)} Within each position bin, prefixes in the lower half of $w_t$ are more often
unrecoverable than those in the upper half.
\textbf{(b)} For trajectories in the bottom and top quintiles of $w_{0.1L}$, the mean-weight ratio
$\bar w_{\rm low}/\bar w_{\rm high}$ falls from $\approx0.99$ at $u=0.1$ to $\approx0.67$ at $u=0.9$.
Shuffling $\delta$ across rollouts within position bins keeps the ratio near one over most depths.
\textbf{(c)} After grouping tokens by $t/L$ decile and $|\ell_t|$ quintile, recoverability stays
flat when ranked by $B_t$, whereas ranking by $w_t$ isolates a recoverability gradient from
$56\%$ to $75\%$.}
\label{fig:f2}
\vspace{-6pt}
\end{figure}

The speculative-decoding identity motivates the product-limit weight $w_t^{\rm raw}=\prod_{k<t}(1-\delta_k)$, which, conditional on the realized trajectory, gives the probability that all preceding tokens pass teacher verification. Its log-weights are sensitive to near-certain rejection. For $w_t^{\rm raw}>0$ and $k<t$,
\begin{equation}
\label{eq:raw-sensitivity}
\frac{\partial[-\log w_t^{\rm raw}]}{\partial\delta_k}
=\frac{1}{1-\delta_k}.
\end{equation}
The derivative diverges as $\delta_k\to1$, and a single rejection score close to one can suppress credit throughout the suffix. Trajectory distillation should preserve the monotonic risk ordering encoded by this rejection signal while controlling its influence on subsequent log-weights. We therefore use the soft rejection score $\delta_t$ as a bounded covariate in a Cox proportional-hazards model.

Its per-token hazard rate is a baseline $\lambda_0(t)$ scaled by a relative risk $e^{\beta\delta_t}$,
\begin{equation}
\label{eq:cox-hazard}
  \lambda_t \;=\; \lambda_0(t)\,e^{\beta\delta_t}.
\end{equation}
The corresponding discrete-time hazard is $h_t^{\rm Cox}=1-e^{-\lambda_t}$, which instantiates the lifetime model in Definition~\ref{def:lifetime}. For $\beta\ge0$, the relative risk $e^{\beta\delta_t}$ scales the hazard rate according to local deviation, while $\lambda_0(t)$ specifies the rate at zero deviation. A zero value of $\delta_t$ only indicates that the teacher assigns at least as much probability to the sampled token as the student. The teacher may still struggle to produce a successful continuation from the resulting prefix. The baseline therefore encodes depth-dependent prior risk not fully captured by this one-sided local statistic.

We compute the weights after each rollout completes, using its realized length $L$ in the baseline survival $S_0(t)=1-(t/L)^p$, with $p\ge1$.
Its cumulative hazard is $\Lambda_0(t)=-\log S_0(t)$, with per-step increments
$\lambda_0(t)=\Lambda_0(t)-\Lambda_0(t-1)$ for $1\le t<L$.
Substituting the Cox hazards into \eqref{eq:survival} gives the cumulative hazard $H_t$ and the survival weight $w_t$ used to scale the advantage in \eqref{eq:weighted-adv}.
\begin{equation}
\label{eq:cox}
H_t \;=\; \sum_{k<t}\lambda_0(k)\,e^{\beta\delta_k},
\qquad
w_t \;=\; e^{-H_t}\in(0,1].
\end{equation}
The prior $B_t=S_0(t-1)$ bounds credit even at recoverable prefixes, since deviations can only increase the hazard. The endpoint $S_0(L)=0$ specifies the baseline horizon, not an observed failure. Only increments with $k<L$ enter the weights, so the last token retains positive credit $w_L$.
\endgroup

\begingroup
\begingroup
\setlength{\abovedisplayskip}{3pt plus 2pt minus 1pt}
\setlength{\belowdisplayskip}{3pt plus 2pt minus 1pt}
\setlength{\abovedisplayshortskip}{0pt plus 1pt}
\setlength{\belowdisplayshortskip}{2pt plus 1pt minus 1pt}
\begin{proposition}[Controlled adaptive survival]\label{prop:cox-properties}
Let $\beta\ge0$ and define the prefix-aligned baseline $B_t=\exp(-\sum_{k<t}\lambda_0(k))=S_0(t-1)$. For every $k<t$,
\begin{equation}
\label{eq:cox-influence}
0\;\le\;\frac{\partial[-\log w_t]}{\partial\delta_k}
=\beta\lambda_0(k)e^{\beta\delta_k}
\;\le\;\beta e^\beta\lambda_0(k),
\end{equation}
so that, uniformly in $L$ and $p\ge1$,
\begin{equation}
\label{eq:cox-suffix-influence}
\sum_{t>k}\frac{\partial[-\log w_t]}{\partial\delta_k}\;\le\;\beta e^{\beta},
\end{equation}
and the survival weight satisfies
\begin{equation}
\label{eq:cox-envelope}
B_t^{e^\beta}\;\le\;w_t\;\le\;B_t.
\end{equation}
At fixed $L,\beta,p$, pointwise larger deviations yield no larger survival weights or effective credit horizon $L_{\rm eff}(y)=\sum_{t=1}^{L}w_t$. As deviations vanish pointwise, $w_t\to B_t$ and $L_{\rm eff}(y)\to\sum_{t=1}^{L}B_t$.
\end{proposition}
\endgroup

Proposition~\ref{prop:cox-properties}, proved in Appendix~\ref{app:proof-cox-properties}, characterizes how Cox-OPD allocates optimization credit.
The product-limit construction has an exact verification interpretation, while the Cox link bounds the cumulative sensitivity of subsequent log-weights to any single deviation score by $\beta e^\beta$, uniformly in trajectory length. The corresponding product-limit sensitivity, $(L-k)/(1-\delta_k)$, grows with the suffix length and diverges as $\delta_k\to1$.

The slope $\beta$ controls how strongly the hazard responds to local deviation.
The shape $p$ controls how this sensitivity varies along the trajectory.
At $p=1$ the baseline failure mass is uniform over normalized length, while $p>1$ pushes it toward the tail. 
The smaller early baseline hazard reduces the sensitivity in \eqref{eq:cox-influence}, helping preserve credit near the start of the trajectory.
At fixed $L,\beta,p$, pointwise reductions in deviation cannot shorten the effective credit horizon.
This self-annealing reduces the additional downweighting due to deviation and recovers the baseline profile $B_t$ as deviations vanish, preserving the survival prior.
Figure~\ref{fig:f3c} illustrates this behavior during training.
Algorithm~\ref{alg:cox-opd} summarizes one training iteration.
\endgroup

\begin{algorithm}[!t]
\caption{Cox-OPD (one training iteration)}
\label{alg:cox-opd}
\begin{algorithmic}[1]
\Require student $\pi_\theta$, teacher $\pi_T$, prompt batch, slope $\beta\ge0$, shape $p\ge1$
\State $\pi_0\gets\pi_\theta$ \Comment{freeze rollout snapshot}
\For{each prompt $x$}
    \State sample $y\sim\pi_0(\cdot\mid x)$ of length $L$ and cache $\log\pi_0(y_t\mid s_t)$, $\log\pi_T(y_t\mid s_t)$
    \State $\ell_t\gets\log\pi_0(y_t\mid s_t)-\log\pi_T(y_t\mid s_t)$ \Comment{log-ratio \eqref{eq:ell}}
    \State $\delta_t\gets(1-e^{-\ell_t})^{+}$ \Comment{deviation \eqref{eq:deviation}}
    \State $\lambda_0(t)\gets\Lambda_0(t)-\Lambda_0(t-1)$ for $t<L$, with $\Lambda_0(t)=-\log\big(1-(t/L)^{p}\big)$ \Comment{baseline hazard}
    \State $w_t\gets e^{-H_t}$ with $H_t=\sum_{k<t}\lambda_0(k)\,e^{\beta\delta_k}$ \Comment{survival weight \eqref{eq:cox}}
    \State $\hat A_t\gets-\,\sg[w_t]\,\ell_t$ \Comment{weighted advantage \eqref{eq:weighted-adv}, vanilla OPD uses $-\ell_t$}
\EndFor
\State update $\theta$ on the clipped objective \eqref{eq:ppo} with advantages $\hat A_t$
\end{algorithmic}
\end{algorithm}

\begingroup
\paragraph{An empirical check on the modeled lifetime}
Definition~\ref{def:lifetime} specifies a latent lifetime that is never observed, and Figure~\ref{fig:f1a} motivates this view by comparing recoverability across outcome groups.
We compute survival weights from cached rollout scores and realized lengths without outcome labels.
Figure~\ref{fig:f2} tests whether these weights track independently measured teacher recoverability.
Within bins of normalized position, prefixes with lower weights are more often classified as unrecoverable (Figure~\ref{fig:f2a}).
Shuffling deviations across trajectories within position bins removes the weight separation between trajectory groups (Figure~\ref{fig:f2b}).
Figure~\ref{fig:f2c} shows that higher survival weights remain associated with higher teacher recoverability within groups defined by normalized position and $|\ell_t|$.
These patterns show how accumulated prefix evidence shapes credit assignment beyond position alone.
\endgroup

\begingroup
\section{Experiments}
\label{sec:experiments}

\subsection{Experimental setup}
\label{sec:exp:setup}

\paragraph{Models and data}
We distill Qwen3 students at three scales (0.6B, 1.7B, and 4B) from
either Qwen3-4B-Instruct-2507 or Qwen3-30B-A3B-Instruct-2507, with all models
in non-thinking mode~\citep{yang2025qwen3}. Training uses 57K DeepMath problems
of difficulty 6 or above and 25K Eurus-RL-Code problems~\citep{he2025deepmath,cui2025prime}.

\paragraph{Training details}
We follow the G-OPD training setup and build on its \texttt{verl}
codebase.\footnote{\url{https://github.com/RUCBM/G-OPD}} For single-teacher
distillation, we compare Cox-OPD with reproduced OPD and IW-OPD baselines under
identical settings. Each update samples one on-policy response for each of 1,024 prompts,
with the PPO mini-batch also set to 1,024. All methods are trained for two epochs
using a learning rate of $10^{-5}$, PPO clipping of 0.2, and maximum prompt and
response lengths of 2,048 and 16,384 tokens. Token-level rollout correction uses a threshold of 5.0,
while generation uses temperature 1.0 and top-$p$ 1.0. For Cox-OPD, we fix the
deviation sensitivity at $\beta=3$ and the baseline shape at $p=2$. Further training details are provided in
Appendix~\ref{app:implementation}.

\paragraph{Evaluation}
All reported results are averaged over three evaluation runs.
Math results use Math-Verify mean@32 accuracy on AIME24/25/26 and
HMMT25, averaging its February and November sets. Code results use EvalPlus
pass@1 ($n=4$) on \mbox{HumanEval+} and MBPP+. Multi-teacher evaluation also
includes LiveCodeBench (LCB). We use temperature 1.0 and top-$p$ 1.0.
Further details are provided in Appendix~\ref{app:evaluation-details}.

\subsection{Main results}
\label{sec:exp:survival-opd}

\paragraph{Single-teacher distillation}
\label{sec:exp:single-teacher}
Across all six teacher-student pairs, Cox-OPD improves Avg over OPD
by up to $1.98$ points (Tables~\ref{tab:main-30b} and~\ref{tab:main-4b}).
The gains are strongest for the 4B student under both teachers and extend across
math and code. Cox-OPD also improves average performance over IW-OPD, highlighting
the value of using accumulated hazards to model a trajectory-dependent lifetime for teacher matching.

\paragraph{Multi-teacher distillation}
\label{sec:exp:multi-teacher}

The multi-teacher experiment replaces a single fixed teacher with two
domain experts, routing math and code prompts to Qwen3-4B RL-Math and RL-Code,
respectively. Cox-OPD improves over OPD across all three student scales in both
domains (Table~\ref{tab:multi-teacher}). Distillation enables the 4B student to
match the post-RL reference teachers on average in math ($\Delta=+0.14$)
and code ($\Delta=+0.07$). Our survival-based extension further raises
the math and code averages to $58.65$ and $63.51$, providing further evidence
for the effectiveness of survival-based credit assignment.

\paragraph{Broader model families and tasks}
We further compare Cox-OPD with vanilla OPD on agentic tool use,
multilingual instruction following, and three-teacher distillation with a student
from a non-Qwen family (Appendix~\ref{app:broader-settings}). Relative to vanilla
OPD, Cox-OPD improves the overall score by $3.75\%$ on $\tau^2$-bench and $2.06\%$
in the three-teacher setting. On Multi-IF, both methods approach the teacher's
overall score, with Cox-OPD further improving final-turn performance.

\brokenpenalty=10000
\setlength{\floatsep}{8pt plus 1pt minus 1pt}
\setlength{\textfloatsep}{6pt plus 1pt minus 1pt}

\begin{table}[!t]
\centering
\small
\resulttablestyle
\setlength{\tabcolsep}{4.85pt}
\renewcommand{\arraystretch}{1.05}
\captionsetup{skip=6pt}
\caption{\textbf{Single-teacher distillation from Qwen3-30B-A3B-Instruct-2507.}
Math results are mean@32 accuracy (\%), code results are EvalPlus pass@1 (\%)
estimated with $n=4$. Best results are shown in
\textbf{bold}.}
\label{tab:main-30b}
\begin{tabular}{llc@{\hspace{7.0pt}}c@{\hspace{7.0pt}}c@{\hspace{7.0pt}}c!{{\color{black!28}\vrule width 0.35pt}}ccc}
\toprule
\multirow{2}{*}{\textbf{Student}} & \multirow{2}{*}{\textbf{Method}}
 & \multicolumn{4}{c}{\resultheading{Math}} & \multicolumn{2}{c}{\resultheading{Code}}
 & \multirow{2}{*}{\textbf{Avg}} \\
\cmidrule(lr){3-6} \cmidrule(lr){7-8}
 & & AIME24 & AIME25 & AIME26 & HMMT25 & HE+ & MBPP+ & \\
\midrule
\multicolumn{2}{l}{\textit{Teacher Model}} & 75.00 & 61.56 & 75.10 & 49.06 & 81.86 & 77.18 & 69.96 \\
\midrule
\multirow{3}{*}{Qwen3-4B}
 & OPD     & 56.35 & 46.15 & 54.06 & 33.02 & 79.88 & 74.07 & 57.26 \\
 & IW-OPD  & 56.46 & 49.69 & 54.48 & 33.18 & 78.83 & 74.37 & 57.84 \\
\rowcolor{coxhighlight}
 & \coxmethod & \textbf{57.40} & \textbf{50.73} & \textbf{54.79} & \textbf{35.63} & \textbf{81.10} & \textbf{74.83} & \textbf{59.08} \\
\midrule
\multirow{3}{*}{Qwen3-1.7B}
 & OPD     & 36.88 & 28.54 & 26.35 & 14.58 & 69.51 & 58.99 & 39.14 \\
 & IW-OPD  & 34.27 & 29.38 & 26.25 & 15.26 & 68.24 & 58.85 & 38.71 \\
\rowcolor{coxhighlight}
 & \coxmethod & \textbf{37.19} & \textbf{29.69} & \textbf{29.38} & \textbf{17.08} & \textbf{70.10} & \textbf{59.99} & \textbf{40.57} \\
\midrule
\multirow{3}{*}{Qwen3-0.6B}
 & OPD     & 9.69 & 17.50 & 13.02 & 8.07 & 40.85 & 43.12 & 22.04 \\
 & IW-OPD  & 9.48 & 16.15 & 13.30 & 8.18 & 40.67 & \textbf{43.83} & 21.94 \\
\rowcolor{coxhighlight}
 & \coxmethod & \textbf{11.25} & \textbf{19.27} & \textbf{13.33} & \textbf{8.40} & \textbf{40.97} & 43.54 & \textbf{22.79} \\
\bottomrule
\end{tabular}
\end{table}

\begin{table}[!t]
\centering
\small
\resulttablestyle
\setlength{\tabcolsep}{4.85pt}
\renewcommand{\arraystretch}{1.05}
\captionsetup{skip=6pt}
\caption{\textbf{Single-teacher distillation from Qwen3-4B-Instruct-2507.}
Math results are mean@32 accuracy (\%), code results are EvalPlus pass@1 (\%)
estimated with $n=4$. Best results are shown in
\textbf{bold}.}
\label{tab:main-4b}
\begin{tabular}{llc@{\hspace{7.0pt}}c@{\hspace{7.0pt}}c@{\hspace{7.0pt}}c!{{\color{black!28}\vrule width 0.35pt}}ccc}
\toprule
\multirow{2}{*}{\textbf{Student}} & \multirow{2}{*}{\textbf{Method}}
 & \multicolumn{4}{c}{\resultheading{Math}} & \multicolumn{2}{c}{\resultheading{Code}}
 & \multirow{2}{*}{\textbf{Avg}} \\
\cmidrule(lr){3-6} \cmidrule(lr){7-8}
 & & AIME24 & AIME25 & AIME26 & HMMT25 & HE+ & MBPP+ & \\
\midrule
\multicolumn{2}{l}{\textit{Teacher Model}} & 61.98 & 47.50 & 53.23 & 36.56 & 78.66 & 73.15 & 58.51 \\
\midrule
\multirow{3}{*}{Qwen3-4B}
 & OPD     & 57.71 & 43.96 & 50.62 & 31.97 & 78.56 & 70.85 & 55.61 \\
 & IW-OPD  & 54.37 & 45.73 & 51.15 & 32.84 & 79.83 & 71.14 & 55.84 \\
\rowcolor{coxhighlight}
 & \coxmethod & \textbf{57.81} & \textbf{46.88} & \textbf{53.44} & \textbf{34.22} & \textbf{81.23} & \textbf{71.93} & \textbf{57.59} \\
\midrule
\multirow{3}{*}{Qwen3-1.7B}
 & OPD     & 35.10 & 26.87 & 25.00 & 13.49 & 68.24 & 57.13 & 37.64 \\
 & IW-OPD  & 35.93 & 26.67 & 27.15 & 14.37 & 69.51 & 58.42 & 38.68 \\
\rowcolor{coxhighlight}
 & \coxmethod & \textbf{36.35} & \textbf{27.08} & \textbf{28.02} & \textbf{15.21} & \textbf{69.72} & \textbf{59.34} & \textbf{39.29} \\
\midrule
\multirow{3}{*}{Qwen3-0.6B}
 & OPD     & \textbf{12.71} & \textbf{18.75} & 11.04 & 7.34 & 43.56 & 44.27 & 22.95 \\
 & IW-OPD  & 11.25 & 18.54 & 11.25 & 8.12 & \textbf{46.34} & \textbf{45.59} & 23.52 \\
\rowcolor{coxhighlight}
 & \coxmethod & 12.19 & 17.81 & \textbf{13.23} & \textbf{8.65} & 46.10 & 45.34 & \textbf{23.89} \\
\bottomrule
\end{tabular}
\end{table}

\begin{table}[t]
\centering
\scriptsize
\resulttablestyle
\setlength{\tabcolsep}{2.6pt}
\renewcommand{\arraystretch}{1.00}
\captionsetup{skip=5pt}
\caption{\textbf{Multi-teacher distillation from Qwen3-4B RL-Math and RL-Code.}
Prompts are routed to their domain teachers. Math scores are mean@32 accuracy;
code scores are pass@1 ($n=4$), using EvalPlus for HE+/MBPP+
and the LiveCodeBench v6 protocol for LCB.
Best results are in \textbf{bold}.}
\label{tab:multi-teacher}
\resizebox{\textwidth}{!}{%
\begin{tabular}{llc@{\hspace{3.6pt}}c@{\hspace{3.6pt}}c@{\hspace{3.6pt}}c@{\hspace{3.6pt}}c!{{\color{black!28}\vrule width 0.35pt}}cccc}
\toprule
\multirow{2}{*}{\textbf{Student}} & \multirow{2}{*}{\textbf{Method}}
 & \multicolumn{5}{c}{\resultheading{Math reasoning}}
 & \multicolumn{4}{c}{\resultheading{Code generation}} \\
\cmidrule(lr){3-7} \cmidrule(lr){8-11}
 & & AIME24 & AIME25 & AIME26 & HMMT25 & Avg.
 & HE+ & MBPP+ & LCB & Avg. \\
\midrule
\multicolumn{2}{l}{\makebox[0pt][l]{\textit{Reference teachers (Qwen3-4B RL variants)}}}
 & \multicolumn{5}{c}{\textit{RL-Math}} & \multicolumn{4}{c}{\textit{RL-Code}} \\
4B & & 68.65 & 58.54 & 61.67 & 40.73 & 57.40 & 87.7 & 72.4 & 28.29 & 62.80 \\
\midrule
\multirow{3}{*}{4B}
 & Base           & 23.12 & 20.21 & 15.63 & 9.79 & 17.19 & 76.20 & 64.50 & 16.86 & 52.52 \\
 & OPD            & 67.40 & \textbf{60.63} & 60.73 & 41.41 & 57.54
 & 87.96 & 72.42 & 28.23 & 62.87 \\
\rowcolor{coxhighlight}
 & \coxmethod & \textbf{69.58} & \textbf{60.63} & \textbf{62.08} & \textbf{42.30} & \textbf{58.65}
 & \textbf{89.02} & \textbf{73.08} & \textbf{28.43} & \textbf{63.51} \\
\midrule
\multirow{3}{*}{1.7B}
 & Base           & 12.29 & 12.92 & 8.02 & 4.90 & 9.53 & 60.40 & 52.80 & 12.43 & 41.88 \\
 & OPD            & 44.90 & \textbf{36.15} & 36.67 & 20.94 & 34.67 & 75.61 & 62.96 & 22.14 & 53.57 \\
\rowcolor{coxhighlight}
 & \coxmethod & \textbf{46.67} & 35.94 & \textbf{38.85} & \textbf{21.77} & \textbf{35.81}
 & \textbf{75.91} & \textbf{63.03} & \textbf{23.43} & \textbf{54.12} \\
\midrule
\multirow{3}{*}{0.6B}
 & Base           & 1.56 & 3.33 & 0.42 & 1.56 & 1.72 & 29.00 & 28.20 & 1.14 & 19.45 \\
 & OPD            & 18.54 & 25.94 & \textbf{19.27} & 13.28 & 19.26 & 56.10 & 47.88 & 17.43 & 40.47 \\
\rowcolor{coxhighlight}
 & \coxmethod & \textbf{19.27} & \textbf{27.19} & \textbf{19.27} & \textbf{14.64}
 & \textbf{20.09} & \textbf{57.93} & \textbf{49.67} & \textbf{17.71} & \textbf{41.77} \\
\bottomrule
\end{tabular}%
}
\end{table}

\Needspace{6\baselineskip}\subsection{A closer look at the survival prior}
\label{sec:exp:analysis}
\paragraph{Credit assignment and training dynamics}
Beyond downstream accuracy, we analyze how survival weighting redistributes credit
and adapts during training. With total credit matched to uniform OPD on each rollout,
Cox-OPD allocates $55\%$ of the budget to the head and $9\%$ to the tail
(Figure~\ref{fig:f3a}), isolating credit redistribution from changes in total credit.
In Figure~\ref{fig:f3b}, Cox-OPD keeps the cumulative sensitivity of subsequent log-weights
to each observed deviation below the $\beta e^\beta$ bound in
Proposition~\ref{prop:cox-properties}, whereas the median sensitivity under the raw
product-limit rule exceeds this threshold. Figure~\ref{fig:f3c} illustrates self-annealing
under fixed $\beta$ and $p$, with survival weighting retaining more credit on average
as training progresses.

\begingroup
\setlength{\intextsep}{8pt plus 1pt minus 1pt}
\begin{figure}[!htb]
\centering
\captionsetup{font=small,skip=4pt}
\captionsetup[subfigure]{skip=1pt}
\makebox[\textwidth][c]{%
\begin{subfigure}[t]{0.29\textwidth}
\includegraphics[width=\linewidth]{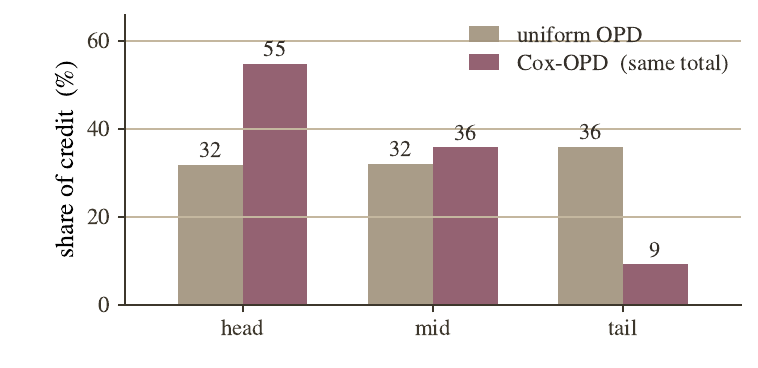}
\caption{Credit share by region}
\label{fig:f3a}
\end{subfigure}%
\begin{subfigure}[t]{0.33\textwidth}
\includegraphics[width=\linewidth]{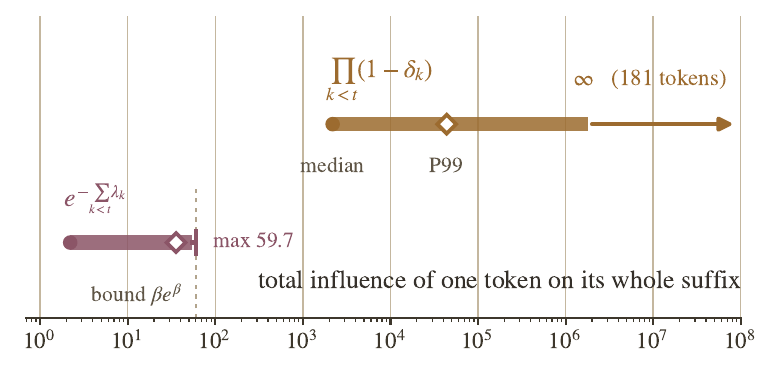}
\caption{Bounded per-token influence}
\label{fig:f3b}
\end{subfigure}%
\begin{subfigure}[t]{0.38\textwidth}
\raisebox{-2.5pt}[\height][\depth]{\includegraphics[width=\linewidth]{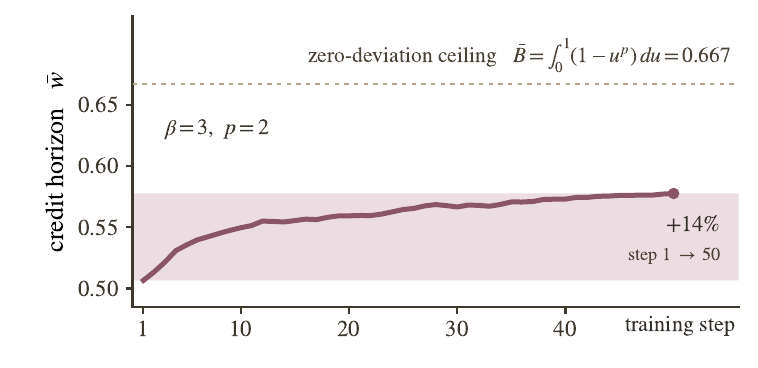}}
\caption{Training-time self-annealing}
\label{fig:f3c}
\end{subfigure}
}
\caption{\textbf{(a)} The credit proxy $w_t|\ell_t|$ is rescaled per rollout
to match uniform OPD's total budget. Grey bars pool Figure~\ref{fig:f1c} over outcomes.
\textbf{(b)} \textcolor{figcox}{Cox} suffix influence stays below $\beta e^\beta$,
whereas the \textcolor{figraw}{product-limit} median exceeds it.
Dots and diamonds mark medians and $99$th percentiles, respectively.
\textbf{(c)} With $\beta=3$, $p=2$ fixed (continuous-depth zero-deviation baseline $\bar B=2/3$),
the mean normalized credit horizon $\bar w=\E_y[L_{\rm eff}(y)/L(y)]$ grows by $14\%$ over 50 steps,
consistent with self-annealing.}
\label{fig:f3}
\end{figure}
\endgroup

\begingroup
\setlength{\intextsep}{8pt plus 1pt minus 1pt}
\begin{figure}[!htb]
\centering
\captionsetup{font=small,skip=4pt}
\captionsetup[subfigure]{font=small,skip=5pt,justification=centering,singlelinecheck=false}
\resulttablestyle
\newsavebox{\ablhazardbox}
\newsavebox{\ablparameterbox}
\newsavebox{\abltradeoffbox}
\newlength{\ablpanelheight}
\begin{lrbox}{\ablhazardbox}
\begin{minipage}{0.33\textwidth}
\centering
\fontsize{8}{9.5}\selectfont
\setlength{\tabcolsep}{2pt}
\renewcommand{\arraystretch}{1.02}
\begin{tabular}{@{}>{\raggedright\arraybackslash}p{\dimexpr\linewidth-5.8em-4\tabcolsep\relax}>{\raggedleft\arraybackslash}p{2.9em}>{\raggedleft\arraybackslash}p{2.9em}@{}}
\toprule
\textbf{Hazard design} & $\Delta_{25}$ & $\Delta_{26}$ \\
\midrule
direct product-limit                                                          & $-2.40$ & $-0.65$ \\
\mbox{clipped product-limit} \newline {\scriptsize (clip each $\delta_t$ at $0.99$)} & $+1.55$ & $+0.24$ \\
constant baseline       \newline {\scriptsize ($\lambda_0=1$)}              & $+3.05$ & $+0.48$ \\
binary deviation       \newline {\scriptsize ($\delta_t\to\mathbf{1}\{\delta_t>0\}$)} & $+3.18$ & $+0.45$ \\
signed deviation                                                             & $+1.08$ & $-0.85$ \\
\midrule
\rowcolor{coxhighlight}
\coxmethod                                                               & $\mathbf{+4.58}$ & $\mathbf{+0.73}$ \\
\bottomrule
\end{tabular}
\end{minipage}
\end{lrbox}
\begin{lrbox}{\ablparameterbox}
\begin{minipage}{0.22\textwidth}
\centering
\fontsize{8}{9.5}\selectfont
\setlength{\tabcolsep}{2pt}
\renewcommand{\arraystretch}{1.10}
\begin{tabular}{@{}>{\centering\arraybackslash}p{0.11\linewidth}>{\centering\arraybackslash}p{0.17\linewidth}>{\raggedleft\arraybackslash}p{\dimexpr0.36\linewidth-3\tabcolsep\relax}>{\raggedleft\arraybackslash}p{\dimexpr0.36\linewidth-3\tabcolsep\relax}@{}}
\toprule
$p$ & $\beta$ & $\Delta_{25}$ & $\Delta_{26}$ \\
\midrule
\multirow{4}{*}{1}
 & 0          & $+1.20$ & $+0.10$ \\
 & 1          & $+2.40$ & $+0.32$ \\
 & \cellcolor{coxgroupone}2 & \cellcolor{coxgroupone}$+4.12$ & \cellcolor{coxgroupone}$+0.62$ \\
 & 3          & $+3.65$ & $+0.51$ \\
\midrule
\multirow{2}{*}{2}
 & \cellcolor{coxgrouptwo}\textbf{3} & \cellcolor{coxgrouptwo}$\mathbf{+4.58}$ & \cellcolor{coxgrouptwo}$\mathbf{+0.73}$ \\
 & 4          & $+4.28$ & $+0.67$ \\
\midrule
\multirow{2}{*}{3}
 & 3          & $+2.98$ & $+0.43$ \\
 & \cellcolor{coxgroupthree}4 & \cellcolor{coxgroupthree}$+4.18$ & \cellcolor{coxgroupthree}$+0.64$ \\
\bottomrule
\end{tabular}
\end{minipage}
\end{lrbox}
\begin{lrbox}{\abltradeoffbox}
\includegraphics[width=0.43\textwidth,trim=7pt 7pt 7pt 7pt,clip]{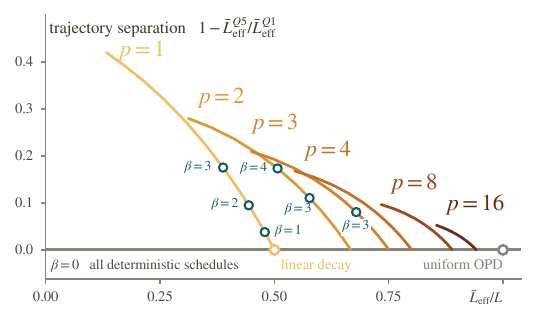}
\end{lrbox}
\setlength{\ablpanelheight}{\dimexpr\ht\ablhazardbox+\dp\ablhazardbox\relax}
\ifdim\dimexpr\ht\ablparameterbox+\dp\ablparameterbox\relax>\ablpanelheight
  \setlength{\ablpanelheight}{\dimexpr\ht\ablparameterbox+\dp\ablparameterbox\relax}
\fi
\ifdim\dimexpr\ht\abltradeoffbox+\dp\abltradeoffbox\relax>\ablpanelheight
  \setlength{\ablpanelheight}{\dimexpr\ht\abltradeoffbox+\dp\abltradeoffbox\relax}
\fi
\begin{subfigure}[t]{0.33\textwidth}
\centering
\begin{minipage}[t][\ablpanelheight][t]{\linewidth}\vspace{0pt}
\usebox{\ablhazardbox}
\end{minipage}
\caption{Hazard variants}
\label{fig:abl-design}
\end{subfigure}\hfill
\begin{subfigure}[t]{0.22\textwidth}
\centering
\begin{minipage}[t][\ablpanelheight][t]{\linewidth}\vspace{0pt}
\usebox{\ablparameterbox}
\end{minipage}
\caption{Parameter ablation}
\label{fig:abl-hparam}
\end{subfigure}\hfill
\begin{subfigure}[t]{0.43\textwidth}
\centering
\begin{minipage}[t][\ablpanelheight][t]{\linewidth}\vspace{0pt}
\usebox{\abltradeoffbox}
\end{minipage}
\caption{Credit-separation trade-off}
\label{fig:tradeoff}
\end{subfigure}
\caption{\textbf{Ablations and credit-assignment trade-off.}
\textbf{(a)} Mean@32 gains over uniform OPD on AIME25 ($\Delta_{25}$) and AIME26 ($\Delta_{26}$)
for alternative hazard designs.
\textbf{(b)} Parameter sweep including position-only linear decay at $\beta=0$, $p=1$.
\textbf{(c)} Normalized credit horizon versus trajectory separation.
$Q_1$ and $Q_5$ denote the lowest and highest quintiles of trajectories ranked by
mean token deviation $\bar\delta=L^{-1}\sum_{t=1}^{L}\delta_t$, respectively.}
\label{fig:ablations}
\end{figure}
\endgroup

\paragraph{Hazard designs and parameters}
Following the 4B-student setup in Table~\ref{tab:main-30b}, we report mean@32 gains over
uniform OPD on AIME25/26. Figure~\ref{fig:abl-design} shows that Cox-OPD performs best
across alternative hazard designs, with the raw product-limit rule reducing accuracy and the simplified
variants yielding smaller gains, suggesting that both the shaped baseline and graded
deviation contribute to the improvement. The signed variant further supports the one-sided deviation design; its definition and additional horizon comparisons are given in Appendix~\ref{app:additional-designs}. Figure~\ref{fig:abl-hparam} shows that the default
$(\beta,p)=(3,2)$ performs best, while several alternatives achieve comparable gains.
More broadly, the results slightly favor moderately large values of $\beta$, consistent with sufficient
sensitivity to deviation without excessive loss of credit horizon.
\par\Needspace{3\baselineskip}\noindent
Figure~\ref{fig:tradeoff} illustrates the trade-off between normalized credit horizon
and trajectory separation. At $\beta=0$, $p$ controls the deterministic horizon, whereas $\beta>0$
introduces trajectory separation at the cost of some retained credit.
For example, $(\beta,p)=(4,2)$ retains a mean normalized credit horizon of about $0.51$,
close to the $0.50$ of position-only linear decay $(0,1)$.
Its gains over OPD are $4.28$ versus $1.20$ points on AIME25 and $0.67$ versus $0.10$
on AIME26 (Figure~\ref{fig:abl-hparam}). These results suggest that
effective credit assignment benefits from balancing trajectory separation with retained credit.

\par\smallskip
\noindent
\begin{minipage}[t]{0.61\textwidth}
\vspace{0pt}
\noindent\textbf{Toward mitigating cross-domain interference}\hspace{1em}%
We apply the Cox parameterization to math only, code only, both domains, or neither
(vanilla OPD). All variants jointly train a Qwen3-4B student on math and code with the same teacher routing.
Figure~\ref{fig:domain-weighting-trajectories} shows that both single-domain variants
generally improve over vanilla OPD, with the Cox parameterization in both domains
performing best overall on AIME24 and MBPP+.
Across all seven benchmarks, Full Cox generally outperforms vanilla OPD
at matched training checkpoints, with the largest gains on AIME24 and AIME26
(Appendix~\ref{app:training-trajectories}).
These results suggest that survival-based credit assignment can improve joint learning
from multiple domain experts, with the potential to reduce interference between their
supervision signals.
\par
\end{minipage}\hfill
\begin{minipage}[t]{0.37\textwidth}
\vspace{0pt}
\centering
\captionsetup{type=figure,font=small,skip=3pt,belowskip=0pt,justification=centering,singlelinecheck=true}
\includegraphics[width=\linewidth,trim=8pt 8pt 0pt 6pt,clip]{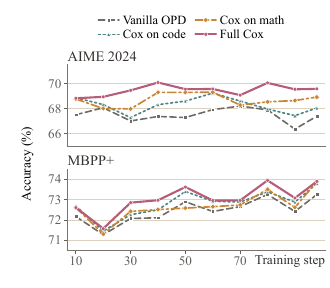}\par
\caption{\textbf{Multi-teacher training trajectories.}}
\label{fig:domain-weighting-trajectories}
\end{minipage}

\par\smallskip

\Needspace{16\baselineskip}
\noindent\textbf{A bonus where the lifetime is observed.}\hspace{1em}%
Speculative decoding makes the latent lifetime in Definition~\ref{def:lifetime}
observable at the first rejected draft token. Within each block,
DFlash \citep{chen2026dflash} uses fixed exponential position weights
$w_k=\exp(-(k-1)/\gamma)$, corresponding to a constant hazard.
\par
\setlength{\intextsep}{3pt plus 1pt minus 1pt}
\setlength{\columnsep}{10pt}
\begin{wrapfigure}{r}{0.35\textwidth}
\centering
\captionsetup{font=small,justification=raggedright,skip=3pt,belowskip=0pt}
\includegraphics[width=\linewidth,trim=6pt 6pt 0pt 1pt,clip]{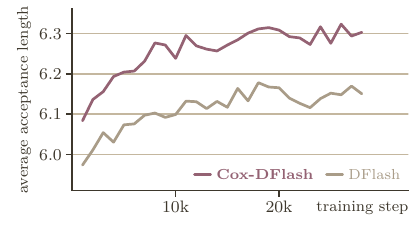}\par
\caption{Cox-DFlash improves mean acceptance length over DFlash across five benchmarks.}
\label{fig:acceptance-length}
\end{wrapfigure}
Cox-DFlash instead conditions
the hazard on target-draft deviation along the realized prefix.
Both methods use the same five-layer draft initialization and frozen
Qwen3-4B target, with all other training and evaluation choices held fixed
(Appendix~\ref{app:drafting-protocol}).
Figure~\ref{fig:acceptance-length} shows that Cox-DFlash achieves a higher mean acceptance length than DFlash.
At the final evaluated checkpoint, the gains range from $0.10$ to
$0.25$ accepted tokens across the five benchmarks
(Appendix~\ref{app:speculative-drafting}).
This extension motivates future work on applying the survival view to a broader class
of trajectory-matching problems.

\par
\WFclear

\setlength{\parskip}{0pt}
\titlespacing*{\paragraph}{0pt}{1.0ex plus .3ex minus .1ex}{1em}
\titlespacing*{\section}{0pt}{1.8ex plus .6ex minus .2ex}{1.0ex plus .2ex}
\section{Related Work}
\label{sec:related}
\vspace{-0.75ex}

\paragraph{Survival analysis and hazard modeling}
Survival analysis represents event times through survival probabilities and hazards
\citep{andersen1993statistical}, with nonparametric survival and cumulative hazard estimators
\citep{kaplan1958nonparametric,nelson1972hazard}. Hazard models capture
covariate effects \citep{cox1972regression,aalen1989linear,andersen1982cox} and accommodate
flexible baseline shapes \citep{royston2002flexible}. In this view, a latent failure time
represents how long teacher matching remains relevant along a rollout, motivating
trajectory-level survival modeling through hazard accumulation.

\vspace{-0.75ex}
\paragraph{On-policy distillation}
OPD learns from teacher feedback on student-generated trajectories to reduce
training-inference mismatch \citep{agarwal2024gkd}, following imitation learning on
learner-visited states \citep{ross2011dagger,lin2020imitkd}. Existing methods introduce
teacher intervention in rollouts \citep{xu2025speculativekd} or adapt
distillation objectives through divergence design
\citep{wen2023fdistill,gu2024minillm,ko2024distillm,jin2026entropyaware} and reward
formulation \citep{yang2026gopd}. Other approaches refine supervision through
token selection \citep{xu2026tip,wang2026teachability} or mismatch correction
\citep{yu2026tide}. Analysis highlights teacher-student compatibility and reports
diminishing gains from teacher continuation at later prefixes in long rollouts
\citep{li2026rethinkingopd}. \citet{ding2026opsa} attribute OPD's gains to
low-probability-token suppression under noisy supervision.

\vspace{-0.75ex}
\paragraph{Credit assignment in trajectory matching}
Trajectory-matching methods differ in how they aggregate and weight teacher feedback.
Sampled token-level reverse-KL assigns credit locally
\citep{lu2025onpolicydistillation}, whereas MiniLLM uses reward-to-go to optimize
sequence-level reverse-KL \citep{gu2024minillm}. Other methods truncate supervision based
on teacher margins \citep{liu2026prefixfade} or apply prefix weighting motivated by a KL-constrained projection
\citep{xie2026iwopd}. In speculative decoding, D-PACE \citep{wu2026dpace} extends DFlash
\citep{chen2026dflash} with weights based on a surrogate of expected accepted
draft length. We obtain survival weights by marginalizing a latent matching
lifetime, connecting trajectory-level credit assignment to hazard modeling.\looseness=-1\par

\vspace{-0.75ex}
\section{Conclusion}
\label{sec:conclusion}
\vspace{-0.75ex}

This work aims to understand on-policy trajectory matching through a survival lens by
modeling teacher matching along each student rollout as a process with a latent lifetime. The
survival formulation provides a principled bridge from latent matching lifetimes to trajectory-level
credit assignment by averaging over the corresponding latent trajectory truncations, with vanilla
OPD recovered at zero hazard. Within this framework, a proportional-hazards model combines prefix
depth with observed student-teacher deviation, giving rise to Cox-OPD. The resulting objective
retains this survival interpretation in a deterministic form suitable for training. Across
mathematical reasoning and code generation, this survival-based extension consistently improves
vanilla OPD across student scales in both single- and multi-teacher settings. Teacher-continuation
evaluations show that survival weights reflect variation in prefix recoverability, while ablations
demonstrate the advantage of the proposed
weighting rule over alternative credit designs.

\vspace{-0.75ex}
\paragraph{Limitations and future work}
The proportional-hazards formulation provides a tractable realization of the survival
view, while richer trajectory-dependent hazards could incorporate evidence beyond prefix depth and
sampled-token deviation. Future work can test such alternatives across model families and domains.
Speculative decoding is a natural extension because rejection exposes the stopping event. More
broadly, the survival perspective may extend to other autoregressive trajectory-matching problems
with latent or observed stopping events.

\par
\endgroup
\bibliography{references}
\bibliographystyle{plainnat}
\clearpage
\appendix
\section{Proofs and additional properties}
\label{app:proofs}

\subsection{Worst-case credit discrepancy}
\label{app:proof-uniform-robustness}

\begin{proof}[Proof of Corollary~\ref{cor:uniform-robustness}]
Let $\mathcal Y=\sigma(x,y)$ and fix an admissible credit sequence $q_t$. Define
\begin{equation}
\mathfrak R(q)
=\sup_{|a_t|\le M_t}
\left|\E_{y,\tau}\!\left[\sum_{t=1}^{L}(q_t-Z_t)a_t\right]\right|.
\end{equation}
The supremum ranges over the $\mathcal Y$-measurable score sequences in the corollary.
Since $w_t=\E[Z_t\mid\mathcal Y]$, the tower property and the triangle inequality give
\begin{equation}
\begin{aligned}
\left|\E_{y,\tau}\!\left[\sum_{t=1}^{L}(q_t-Z_t)a_t\right]\right|
&=\left|\E_y\!\left[\sum_{t=1}^{L}(q_t-w_t)a_t\right]\right|\\
&\le \E_y\!\left[\sum_{t=1}^{L}M_t|q_t-w_t|\right].
\end{aligned}
\end{equation}
The admissible choice $a_t=M_t\operatorname{sign}(q_t-w_t)$ attains this bound,
proving \eqref{eq:uniform-robustness}. Setting $q_t=w_t$ gives zero discrepancy,
while $q_t=1$ gives $\E_y[\sum_{t=1}^{L}M_t(1-w_t)]$.
\end{proof}

\subsection{Rao-Blackwellization of stochastic truncation}
\label{app:rao-blackwell}

Let $a_t$ be $\mathcal Y$-measurable token scores satisfying
$\E_y[(\sum_{t=1}^{L}|a_t|)^2]<\infty$, and define
\begin{equation}
X=\sum_{t=1}^{L}Z_ta_t,
\qquad
\bar X=\sum_{t=1}^{L}w_ta_t.
\end{equation}
Both sums are square-integrable, and Proposition~\ref{prop:truncation} gives
$\bar X=\E[X\mid\mathcal Y]$. The tower property and the law of total variance yield
\begin{equation}
\E[\bar X]=\E[X],
\qquad
\Var(X)=\Var(\bar X)+\E\!\left[\Var(X\mid\mathcal Y)\right].
\end{equation}
Marginalizing $\tau$ therefore removes the conditional variance introduced by sampling
the lifetime while preserving the expected truncated sum.

\subsection{Rejection and total-variation identities}
\label{app:deviation-identities}

Fix a context $s_t$ and write $p(v)=\pi_0(v\mid s_t)$ and $q(v)=\pi_T(v\mid s_t)$.
A sampled token $v\sim p$ satisfies $p(v)>0$ almost surely. Conditional on $s_t$
and $v$, speculative verification accepts the token with probability
$\min(1,q(v)/p(v))$, so its rejection probability is
\begin{equation}
1-\min\left(1,\frac{q(v)}{p(v)}\right)
=\left(1-\frac{q(v)}{p(v)}\right)^+
=\delta_t.
\end{equation}
Averaging over $v\sim p$ at this fixed context gives
\begin{equation}
\E_{v\sim p}[\delta_t]
=\sum_{v:p(v)>q(v)}\bigl(p(v)-q(v)\bigr)
=\frac12\sum_v|p(v)-q(v)|
=\TV(p,q).
\end{equation}

\newpage
\subsection{Controlled adaptive survival}
\label{app:proof-cox-properties}

\begin{proof}[Proof of Proposition~\ref{prop:cox-properties}]
Fix $L$, $\beta\ge0$, and $p\ge1$. For $k<L$, the Cox rate
$\lambda_k=\lambda_0(k)e^{\beta\delta_k}$ induces the discrete hazard
$h_k^{\rm Cox}=1-e^{-\lambda_k}\in[0,1)$. Hence
\begin{equation}
\prod_{k<t}(1-h_k^{\rm Cox})
=\prod_{k<t}e^{-\lambda_k}
=e^{-\sum_{k<t}\lambda_0(k)e^{\beta\delta_k}}
=w_t.
\end{equation}
The restricted lifetime $T=\min(\tau,L)$ is specified by
\begin{equation*}
\Pr(T=k\mid y)=w_k-w_{k+1}\quad(1\le k<L),
\qquad \Pr(T=L\mid y)=w_L.
\end{equation*}
These masses are nonnegative and sum to one, with $T=1$ when $L=1$.
Thus $w_t$ is a valid survival probability under Definition~\ref{def:lifetime},
and Proposition~\ref{prop:truncation} applies.
Appendix~\ref{app:surrogate-implementation} gives the corresponding identity for
the clipped training surrogate.

For $k<t$, differentiating with respect to $\delta_k$ while holding the other
deviation scores fixed gives
\begin{equation}
0\le
\frac{\partial[-\log w_t]}{\partial\delta_k}
=\beta\lambda_0(k)e^{\beta\delta_k}
\le\beta e^\beta\lambda_0(k),
\end{equation}
where the last inequality uses $\delta_k\in[0,1]$. Summing over the suffix gives
\begin{equation}
\sum_{t>k}\frac{\partial[-\log w_t]}{\partial\delta_k}
=(L-k)\beta\lambda_0(k)e^{\beta\delta_k}.
\end{equation}
Convexity of $\Lambda_0$ gives $\lambda_0(k)\le\Lambda_0'(k)$.
With $u=k/L$, convexity of $u\mapsto u^p$ then yields
\begin{equation*}
(L-k)\lambda_0(k)
\le\frac{p\,u^{p-1}(1-u)}{1-u^p}\le1.
\end{equation*}
This proves \eqref{eq:cox-suffix-influence} uniformly in $L$ and $p\ge1$.
The product-limit sensitivity
$(L-k)/(1-\delta_k)$ has no analogous uniform bound.

For the weight envelope, let $\Lambda_t^B=\sum_{k<t}\lambda_0(k)=-\log B_t$.
Since $1\le e^{\beta\delta_k}\le e^\beta$, we have
$\Lambda_t^B\le H_t\le e^\beta\Lambda_t^B$. Exponentiating the negatives gives
\begin{equation}
B_t^{e^\beta}=e^{-e^\beta\Lambda_t^B}
\le w_t
\le e^{-\Lambda_t^B}=B_t,
\end{equation}
which proves \eqref{eq:cox-envelope}. For finite $\ell_t$, multiplying this
envelope by $|\ell_t|$ gives
$B_t^{e^\beta}|\ell_t|\le|\hat A_t|\le B_t|\ell_t|$.
The weight lower bound $B_t^{e^\beta}$ remains positive for finite $L$ and
$\beta$, even when a deviation score equals one.

For two trajectories of the same length with the same $\beta,p$,
$\delta_k^A\ge\delta_k^B$ at every position implies
$H_t^A\ge H_t^B$ and $w_t^A\le w_t^B$. Consequently,
\begin{equation}
L_{\rm eff}(y^A)=\sum_{t=1}^{L}w_t^A
\le\sum_{t=1}^{L}w_t^B=L_{\rm eff}(y^B).
\end{equation}
The tail-sum identity also gives
\begin{equation}
L_{\rm eff}(y)=\sum_{t=1}^{L}w_t
=\E\!\left[\min(\tau,L)\mid y\right],
\end{equation}
so $L_{\rm eff}$ is the conditional restricted mean lifetime.
As deviations vanish pointwise at fixed $L,\beta,p$, we have
$H_t\to\Lambda_t^B$, $w_t\to B_t$, and
$L_{\rm eff}(y)\to\sum_{t=1}^{L}B_t$.
This recovers the baseline credit profile in the zero-deviation limit.
\end{proof}

\paragraph{Early-hazard scaling}
For fixed $k,p,\beta$ as $L\to\infty$, the expansion $-\log(1-z)=z+O(z^2)$ gives
\begin{equation}
\lambda_0(k)
=\log\frac{1-((k-1)/L)^p}{1-(k/L)^p}
=\frac{k^p-(k-1)^p}{L^p}+O(L^{-2p}).
\end{equation}
By \eqref{eq:cox-influence}, the sensitivity of each subsequent log-weight to
this early deviation is $O(L^{-p})$, uniformly over $\delta_k\in[0,1]$.
Summing over the suffix gives $O(L^{1-p})$, which remains bounded for $p=1$
and vanishes for $p>1$.

\clearpage
\section{Implementation details}
\label{app:implementation}

\subsection{Training data, models, and optimization}
\label{app:training-setup}

We use the G-OPD training setup~\citep{yang2026gopd} and its \texttt{verl}
implementation on 57K DeepMath problems of difficulty 6 or above and 25K
Eurus-RL-Code problems~\citep{he2025deepmath,cui2025prime}.
The students are Qwen3-0.6B, Qwen3-1.7B, and Qwen3-4B, with all models in
non-thinking mode~\citep{yang2025qwen3}. Single-teacher runs pair each student with
Qwen3-4B-Instruct-2507 or Qwen3-30B-A3B-Instruct-2507, comparing Cox-OPD,
vanilla OPD~\citep{agarwal2024gkd}, and IW-OPD~\citep{xie2026iwopd} under
shared settings (Table~\ref{tab:implementation}).
Multi-teacher runs jointly train each student on both domains, routing math
and code prompts to Qwen3-4B RL-Math and RL-Code, respectively.

\begin{table}[H]
\centering
\small
\resulttablestyle
\setlength{\tabcolsep}{9pt}
\renewcommand{\arraystretch}{1.08}
\caption{\textbf{OPD training configuration.} The Cox parameters below apply to the
main experiments. Figure~\ref{fig:abl-hparam} reports the parameter ablation.}
\label{tab:implementation}
\begin{tabular}{@{}ll@{}}
\toprule
\textbf{Setting} & \textbf{Value}\\
\midrule
Prompts per rollout batch & 1,024\\
Responses per prompt & 1\\
PPO mini-batch size & 1,024\\
Training epochs & 2\\
Learning rate & $10^{-5}$\\
PPO clipping parameter $\epsilon$ & 0.2\\
Prompt token limit & 2,048\\
Response token limit & 16,384\\
Token-level rollout-correction threshold & 5.0\\
Sampling temperature & 1.0\\
Sampling top-$p$ & 1.0\\
Cox baseline shape $p$ & 2\\
Cox deviation sensitivity $\beta$ & 3\\
\bottomrule
\end{tabular}
\end{table}

\subsection{Benchmarks and evaluation metrics}
\label{app:evaluation-details}

Table~\ref{tab:evaluation-tasks} lists the main benchmarks and
metrics. The Qwen3 math and code evaluations use temperature 1.0 and top-$p$
1.0. Math mean@32 averages
correctness over 32 responses per problem using Math-Verify.
HMMT25 averages the February and November sets. Code results report pass@1
estimated from four responses per problem, with EvalPlus~\citep{liu2023evalplus}
used for HumanEval+ and MBPP+. Multi-teacher code evaluation additionally
includes LiveCodeBench v6~\citep{jain2024livecodebench}. For speculative drafting,
we evaluate on GSM8K and MATH-500~\citep{cobbe2021gsm8k,hendrycks2021math},
HumanEval and MBPP~\citep{chen2021humaneval,austin2021mbpp}, and
MT-Bench~\citep{zheng2023mtbench}.

\begin{table}[H]
\centering
\small
\resulttablestyle
\setlength{\tabcolsep}{5pt}
\renewcommand{\arraystretch}{1.12}
\caption{\textbf{Evaluation tasks and metrics.} Single and multi denote the OPD
teacher setting. Accuracy and pass@1 are
reported as percentages.}
\label{tab:evaluation-tasks}
\begin{tabular}{@{}>{\raggedright\arraybackslash}p{0.25\textwidth}>{\raggedright\arraybackslash}p{0.43\textwidth}>{\raggedright\arraybackslash}p{0.26\textwidth}@{}}
\toprule
\textbf{Task / setting} & \textbf{Benchmarks} & \textbf{Metric}\\
\midrule
\multicolumn{3}{@{}l}{\textit{On-policy distillation}}\\
\addlinespace[2pt]
Math (single / multi) & AIME24, AIME25, AIME26, HMMT25 & Mean@32 accuracy\\
Code (single) & HumanEval+, MBPP+ & Pass@1, $n=4$\\
Code (multi) & HumanEval+, MBPP+, LiveCodeBench (LCB) & Pass@1, $n=4$\\
\midrule
\multicolumn{3}{@{}l}{\textit{Speculative drafting}}\\
\addlinespace[2pt]
Math & GSM8K, MATH-500 & \multirow{3}{0.26\textwidth}{Mean acceptance length}\\
Code & HumanEval, MBPP & \\
Dialogue & \mbox{MT-Bench} & \\
\bottomrule
\end{tabular}
\end{table}

\newpage
\subsection{Computing survival weights}
\label{app:weight-computation}

After generation, we compute each rollout's weights once from its cached
student and teacher log-probabilities and realized length $L$, then use them
as stop-gradient multipliers in \eqref{eq:weighted-adv}. No outcome labels or
additional teacher queries are required. For finite cached scores, the deviation
and baseline cumulative hazard are evaluated in numerically stable form,
\begin{equation}
\delta_t=-\operatorname{expm1}\!\left(-\max(\ell_t,0)\right),
\qquad
\Lambda_0(k)=-\operatorname{log1p}\!\left(-(k/L)^p\right),
\quad k<L,
\end{equation}
where $\operatorname{expm1}(z)=e^z-1$ and $\operatorname{log1p}(z)=\log(1+z)$.

An exclusive cumulative sum of $\lambda_0(k)e^{\beta\delta_k}$ gives $H_t$ in
\eqref{eq:cox}, so $\delta_t$ first affects $w_{t+1}$. This requires $O(L)$
scalar operations and only increments with $k<L$, avoiding the divergent
endpoint $\Lambda_0(L)$. For $L=1$, the sum is empty and $w_1=1$.

\subsection{Survival weighting of the clipped surrogate}
\label{app:surrogate-implementation}

Fix a completed rollout and its cached scores. Write $A_t^0=-\ell_t$ and define
\begin{equation}
\phi_\epsilon(\rho,A)
=\min\!\left\{\rho A,\operatorname{clip}(\rho,1-\epsilon,1+\epsilon)A\right\}.
\end{equation}
For $c\ge0$,
$\phi_\epsilon(\rho,cA)=c\,\phi_\epsilon(\rho,A)$.
With $Z_t=\mathbf1\{\tau\ge t\}$, this gives
\begin{equation}
\begin{aligned}
\E_{\tau\mid y}\!\left[\sum_{t=1}^{L}Z_t\,
\phi_\epsilon(\rho_t(\theta),A_t^0)\right]
&=\sum_{t=1}^{L}w_t\,\phi_\epsilon(\rho_t(\theta),A_t^0)\\
&=\sum_{t=1}^{L}\phi_\epsilon(\rho_t(\theta),w_tA_t^0).
\end{aligned}
\end{equation}
Negating and averaging over rollouts recovers \eqref{eq:ppo} using the
advantages in \eqref{eq:weighted-adv}.
The identity also holds under a shared normalization
independent of $\tau$, yielding an exact marginalization of the sampled surrogate.

\subsection{Speculative decoding setup}
\label{app:drafting-protocol}

We train DFlash~\citep{chen2026dflash} and its extension with our Cox
parameterization (Cox-DFlash)
in SpecForge,\footnote{\url{https://github.com/sgl-project/SpecForge}} using
Qwen3-4B~\citep{yang2025qwen3} as the frozen target and initializing both methods from the released
five-layer checkpoint \texttt{z-lab/Qwen3-4B-DFlash-b16}. Training uses a 10\%
subset of Open-PerfectBlend~\citep{xu2024perfectblend} sampled
proportionally across its data sources, with
responses regenerated by the target in non-thinking mode. Cox-DFlash adds
stop-gradient survival weights to the 15 prediction positions in each 16-token
block, while all other training and evaluation choices remain fixed. We compare
mean acceptance length under greedy decoding on the five benchmarks in
Table~\ref{tab:evaluation-tasks}, reporting benchmark averages in
Figure~\ref{fig:acceptance-length} and individual curves in
Appendix~\ref{app:speculative-drafting}. Table~\ref{tab:drafting-setup}
summarizes the training and evaluation configuration.

\begin{table}[H]
\centering
\small
\resulttablestyle
\setlength{\tabcolsep}{5pt}
\renewcommand{\arraystretch}{1.05}
\caption{\textbf{Speculative-drafting configuration.} Training and evaluation
settings are shared by both methods. Cox parameters apply only to Cox-DFlash.}
\label{tab:drafting-setup}
\begin{tabular}{@{}>{\raggedright\arraybackslash}p{0.24\textwidth}>{\raggedright\arraybackslash}p{0.13\textwidth}>{\raggedright\arraybackslash}p{0.26\textwidth}>{\raggedright\arraybackslash}p{0.23\textwidth}@{}}
\toprule
\textbf{Setting} & \textbf{Value} & \textbf{Setting} & \textbf{Value}\\
\midrule
Block size & 16 tokens & Random seed & 42\\
Training epochs & 6 & Maximum sequence length & 3,072 tokens\\
Precision & bfloat16 & Maximum anchors & 512 per sequence\\
Optimizer & AdamW & Cox sensitivity $\beta$ & 3\\
Learning rate & $10^{-4}$ & Cox baseline shape $p$ & 2\\
Learning-rate schedule & Cosine decay & Decoding & Greedy\\
Warmup & 4\% linear & Prompts per benchmark & 256\\
Gradient norm clipping & 1.0 & Generation limit & 1,024 tokens\\
Global batch size & 14 & Checkpoint interval & 1,000 training steps\\
\bottomrule
\end{tabular}
\end{table}

\clearpage
\section{Additional results}
\label{app:additional-results}

\subsection{Multi-teacher training trajectories}
\label{app:training-trajectories}

\begin{figure}[H]
\centering
\captionsetup{font=small,skip=3pt}
\includegraphics[width=\textwidth]{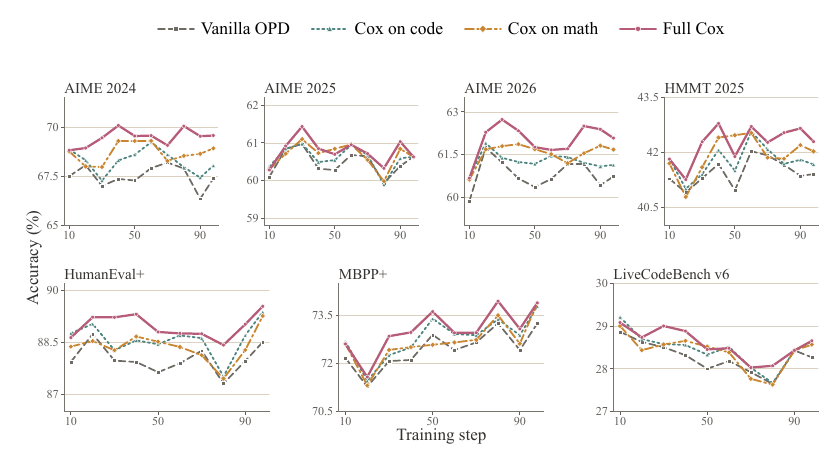}
\caption{\textbf{Multi-teacher training trajectories.}}
\label{fig:training-trajectories-all}
\end{figure}

Figure~\ref{fig:training-trajectories-all} extends
Figure~\ref{fig:domain-weighting-trajectories} to all seven benchmarks for the Qwen3-4B student.
All four variants jointly train on math and code with the same teacher routing.
They differ only in where Cox weighting is applied: math, code, both domains
(Full Cox), or neither (vanilla OPD). Math and code scores are mean@32 accuracy
and pass@1 ($n=4$), respectively, both reported as percentages.
Full Cox generally outperforms vanilla OPD at matched training checkpoints,
with the largest gains on AIME24 and AIME26. On HumanEval+ and LiveCodeBench v6,
this advantage generally persists even when performance fluctuates or declines.

\subsection{Speculative-drafting results}
\label{app:speculative-drafting}

\begin{figure}[H]
\centering
\captionsetup{font=small,skip=3pt}
{\small
\textcolor[HTML]{8B5567}{\rule[0.45ex]{1.8em}{1.2pt}}\,Cox-DFlash
\qquad
\textcolor{figdflash}{\rule[0.45ex]{1.8em}{1.2pt}}\,DFlash}
\par
\begin{minipage}[c]{0.025\textwidth}
\centering
\rotatebox{90}{\small mean acceptance length}
\end{minipage}\hfill
\begin{minipage}[c]{0.965\textwidth}
\centering
\includegraphics[width=0.198\linewidth]{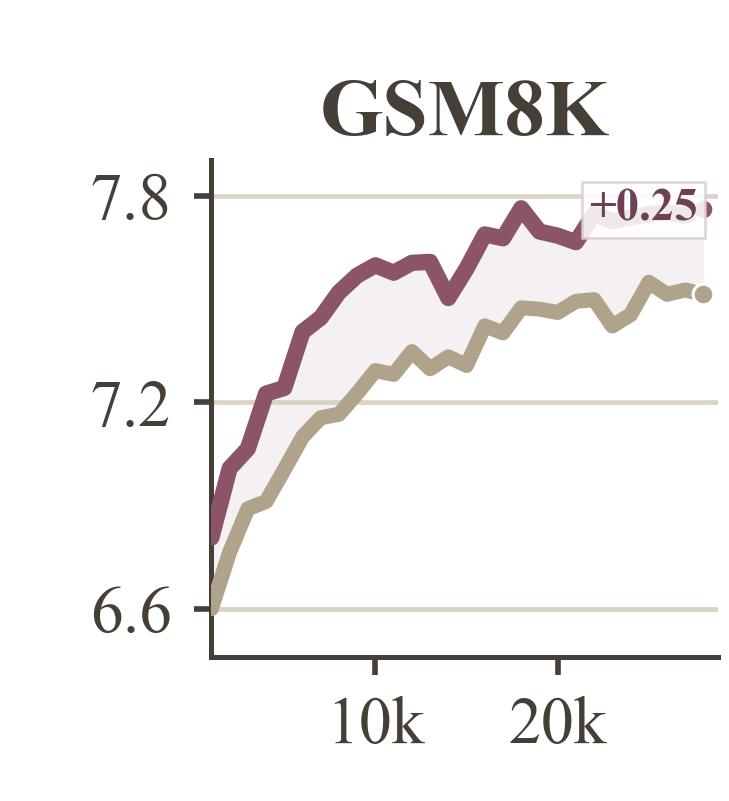}\hfill
\includegraphics[width=0.198\linewidth]{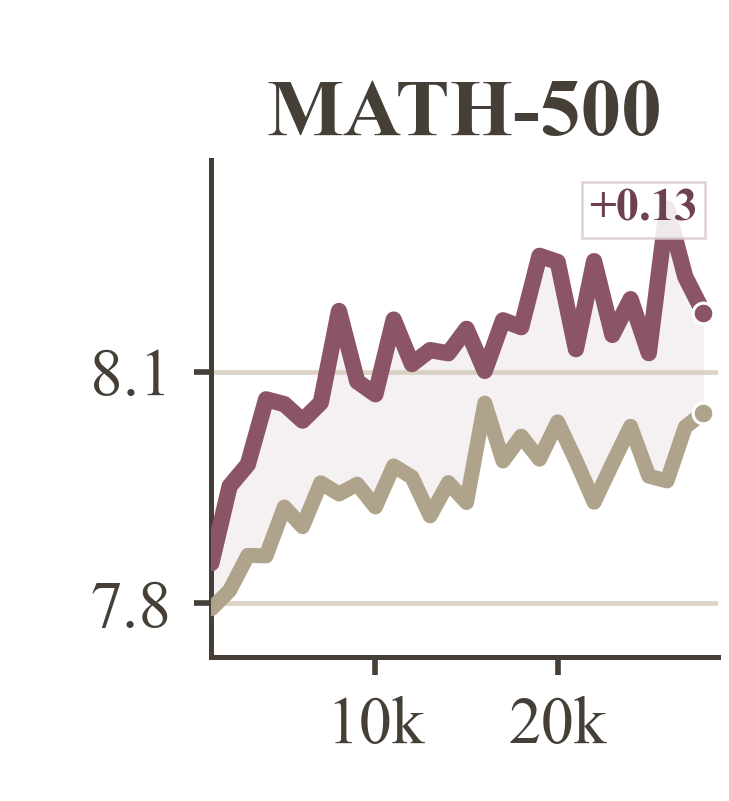}\hfill
\includegraphics[width=0.198\linewidth]{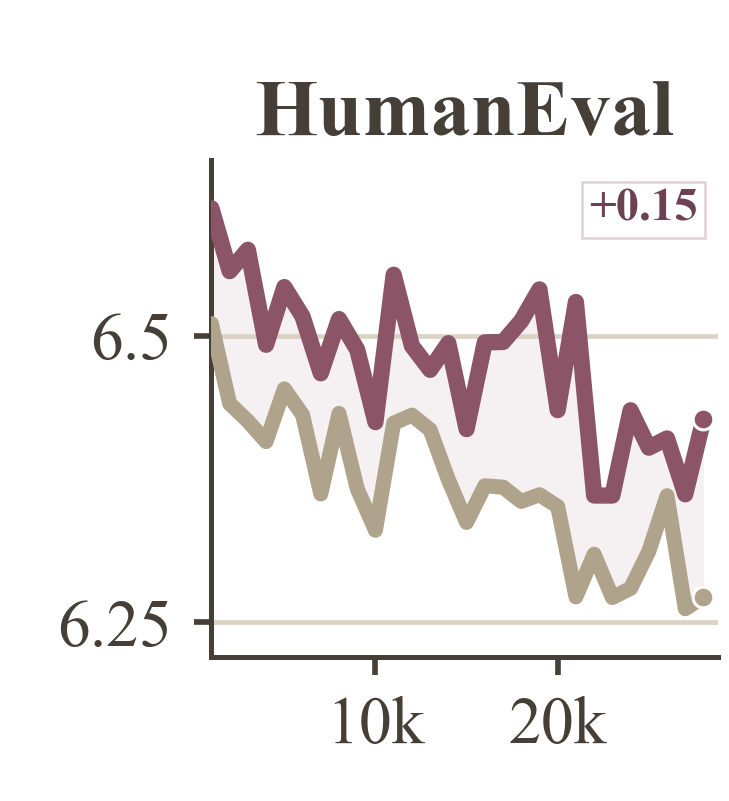}\hfill
\includegraphics[width=0.198\linewidth]{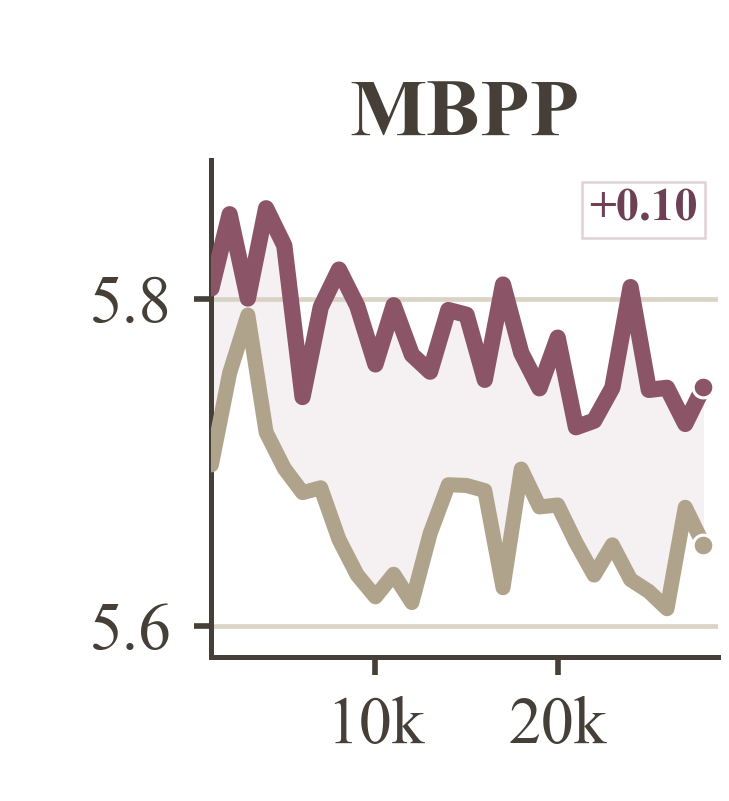}\hfill
\includegraphics[width=0.198\linewidth]{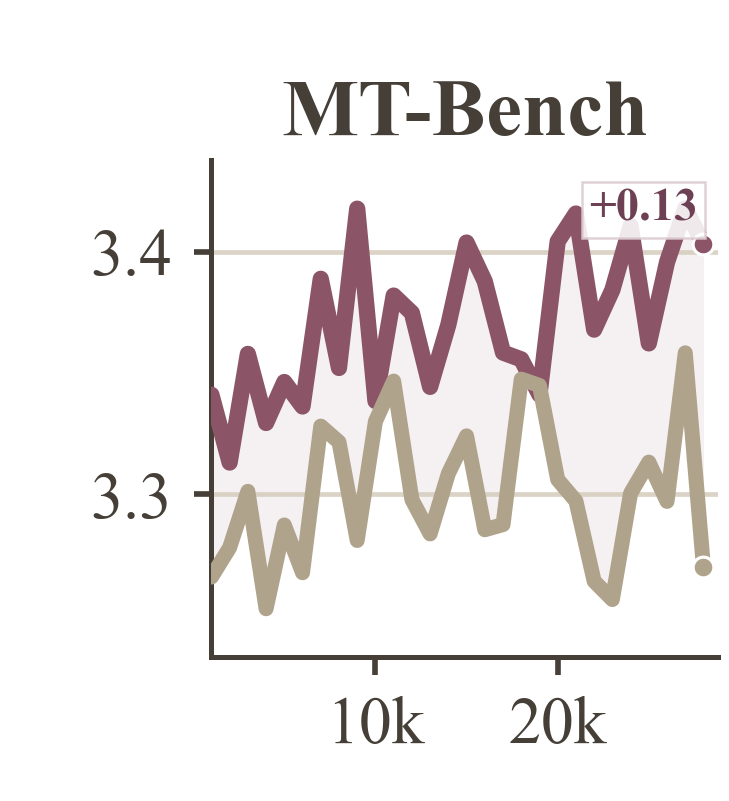}
\end{minipage}
\par\vspace{-3pt}
{\small training step}
\caption{\textbf{Acceptance length across benchmarks.} Shading shows the gap
between methods. Upper-right values show the final gain of Cox-DFlash over DFlash.}
\label{fig:acceptance-length-by-dataset}
\end{figure}

Figure~\ref{fig:acceptance-length-by-dataset} reports mean acceptance length on each
of the five benchmarks. Cox-DFlash generally outperforms DFlash at matched training
checkpoints, including when acceptance length declines on HumanEval and MBPP or
fluctuates on MT-Bench. At the final evaluated checkpoint, the gains range from
$0.10$ to $0.25$ tokens across benchmarks.

\clearpage
\begingroup
\setlength{\parskip}{4pt plus 1pt minus 1pt}
\setlength{\intextsep}{6pt plus 1pt minus 1pt}
\setlength{\textfloatsep}{6pt plus 1pt minus 1pt}
\setlength{\floatsep}{6pt plus 1pt minus 1pt}
\setlength{\abovedisplayskip}{5pt plus 1pt minus 1pt}
\setlength{\belowdisplayskip}{5pt plus 1pt minus 1pt}
\titlespacing*{\paragraph}{0pt}{1.6ex plus .4ex minus .2ex}{1em}
\titlespacing*{\subsection}{0pt}{2.4ex plus .5ex minus .2ex}{1.2ex plus .2ex}
\captionsetup{font=small,skip=4pt}

\subsection{Additional design ablations}
\label{app:additional-designs}

We examine the one-sided deviation and the baseline horizon within the Cox
credit rule. Both comparisons use the Qwen3-4B student and
Qwen3-30B-A3B-Instruct-2507 teacher from Figure~\ref{fig:abl-design}, with
$\beta=3$, $p=2$, and mean@32 evaluation on AIME25/26.

\paragraph{Signed deviation}
We replace the covariate in \eqref{eq:cox-hazard} with
\[
\delta_t^{\rm signed}
=\delta_t-\left(1-\frac{\pi_0(y_t\mid s_t)}{\pi_T(y_t\mid s_t)}\right)^+.
\]
When the teacher assigns the sampled token more probability than the student,
the score is negative and the hazard rate falls below $\lambda_0(t)$.
These local reductions can give later tokens weights above the baseline $B_t$.
The rates remain nonnegative, so the weights
still lie in $(0,1]$ and are non-increasing with position.
The signed variant gains $1.08$ points on AIME25 but loses $0.85$ points on
AIME26 relative to vanilla OPD, compared with gains of $4.58$ and $0.73$ points
for Cox-OPD (Figure~\ref{fig:abl-design}). This comparison favors the one-sided
covariate for credit assignment in this setting.

\paragraph{Fixed versus realized horizon}
We replace the realized length $L$ in $S_0$ with a horizon $H$ of 5,000 or
10,000 tokens fixed before generation. The deviation covariate and Cox
parameters are unchanged, so both variants retain accumulated prefix evidence.
Realized $L$ gives the highest accuracy on both benchmarks among the tested
horizons (Table~\ref{tab:fixed-horizon}). These results support adapting the
depth prior to each completed rollout, whose length varies with the prompt.

\begin{table}[!htb]
\centering
\small
\resulttablestyle
\setlength{\tabcolsep}{6pt}
\renewcommand{\arraystretch}{1.06}
\caption{\textbf{Fixed versus realized baseline horizon.} Mean@32 accuracy
(\%); parentheses give changes from vanilla OPD in percentage points.}
\label{tab:fixed-horizon}
\begin{tabular}{>{\raggedright\arraybackslash}p{\dimexpr.34\textwidth-2\tabcolsep\relax}*{2}{>{\raggedleft\arraybackslash}p{\dimexpr.28\textwidth-2\tabcolsep\relax}}}
\toprule
\textbf{Method / horizon} & \textbf{AIME25} & \textbf{AIME26} \\
\midrule
Vanilla OPD & 46.15 & 54.06 \\
\midrule
Fixed $H=5{,}000$ & 48.25 ($+2.10$) & 52.78 ($-1.28$) \\
Fixed $H=10{,}000$ & 48.89 ($+2.74$) & 53.21 ($-0.85$) \\
\rowcolor{coxhighlight}
Realized $L$ (Cox-OPD) & \textbf{50.73 ($+4.58$)} & \textbf{54.79 ($+0.73$)} \\
\bottomrule
\end{tabular}
\end{table}

\Needspace{10\baselineskip}
\subsection{Broader model families and tasks}
\label{app:broader-settings}

We compare Cox-OPD with vanilla OPD beyond the main Qwen3 math and code
experiments. The first two settings extend task coverage to agentic tool use
and multilingual instruction following. The third uses a non-Qwen student
with three domain experts. Each setting follows the evaluation protocol
specified below. Recovery measures the fraction of the initial
student--teacher gap closed in the aggregate score (Avg., Score, or Total),
\[
\mathrm{Recovery}
=100\,\frac{\mathrm{Score}_{\mathrm{method}}-\mathrm{Score}_{\mathrm{student}}}
{\mathrm{Score}_{\mathrm{teacher}}-\mathrm{Score}_{\mathrm{student}}}.
\]

\paragraph{Agentic tool use}
On $\tau^2$-bench~\citep{barres2025tau2bench}, the Qwen3-4B student learns from
Qwen3-4B-Thinking-2507. Tasks are multi-turn customer-service dialogues with
tool calls, using \texttt{gpt-4o-mini} as the user simulator. We report pass@1
over 100 tasks with four trajectories each. The teacher and initial-student
reference scores are from \citet{sun2026asktodistill}. Cox-OPD improves over
vanilla OPD in all three domains, raising their average from 40.0 to 41.5,
a $3.75\%$ relative gain (Table~\ref{tab:tau2-bench}).

\begin{table}[!htb]
\centering
\small
\resulttablestyle
\setlength{\tabcolsep}{4pt}
\renewcommand{\arraystretch}{1.06}
\caption{\textbf{Agentic tool use on $\tau^2$-bench.} Domain scores and Avg.
are pass@1 percentages. Recovery uses the domain average before rounding.
Bold marks the better distillation result.}
\label{tab:tau2-bench}
\begin{tabular}{>{\raggedright\arraybackslash}p{\dimexpr.24\textwidth-2\tabcolsep\relax}*{4}{>{\raggedleft\arraybackslash}p{\dimexpr.14\textwidth-2\tabcolsep\relax}}>{\raggedleft\arraybackslash}p{\dimexpr.20\textwidth-2\tabcolsep\relax}}
\toprule
\textbf{Method} & \textbf{Airline} & \textbf{Retail} & \textbf{Telecom} & \textbf{Avg.} & \textbf{Recovery (\%)} \\
\midrule
Teacher & 47.5 & 48.1 & 34.4 & 43.3 & 100.0 \\
Student & 15.0 & 17.5 & 10.6 & 14.4 & 0.0 \\
Vanilla OPD & 45.0 & 45.6 & 29.4 & 40.0 & 88.5 \\
\rowcolor{coxhighlight}
\textbf{Cox-OPD} (ours) & \textbf{46.2} & \textbf{46.8} & \textbf{31.5} & \textbf{41.5} & \textbf{93.7} \\
\bottomrule
\end{tabular}
\end{table}

\Needspace{8\baselineskip}
\paragraph{Multilingual multi-turn instruction following}
On Multi-IF~\citep{he2024multiif}, the R1-Distill-Qwen-1.5B student learns from
UltraData-IF-1.5B.\footnote{\url{https://huggingface.co/Thinking-Space/UltraData-IF-1.5B}}
Score averages the four instruction- and conversation-level strict and loose
accuracy measures over eight languages and three turns. Turn~3 is the
last-turn score, and Gain is the change in Score from the initial student.
Vanilla OPD already nearly matches the teacher in overall Score. Cox-OPD
maintains a similar overall score while improving Turn~3 from 28.97 to 29.30,
close to the teacher's 29.31 (Table~\ref{tab:multi-if}).

\begin{table}[!htb]
\centering
\small
\resulttablestyle
\setlength{\tabcolsep}{4pt}
\renewcommand{\arraystretch}{1.06}
\caption{\textbf{Multilingual instruction following on Multi-IF.} Score and
Turn~3 are percentages; Gain is in percentage points. Bold marks the better
distillation result.}
\label{tab:multi-if}
\begin{tabular}{>{\raggedright\arraybackslash}p{\dimexpr.28\textwidth-2\tabcolsep\relax}*{4}{>{\raggedleft\arraybackslash}p{\dimexpr.18\textwidth-2\tabcolsep\relax}}}
\toprule
\textbf{Method} & \textbf{Score} & \textbf{Turn 3} & \textbf{Gain} & \textbf{Recovery (\%)} \\
\midrule
Teacher & 41.21 & 29.31 & --- & 100.0 \\
Student & 30.97 & 22.31 & --- & 0.0 \\
Vanilla OPD & 41.16 & 28.97 & $+10.19$ & 99.5 \\
\rowcolor{coxhighlight}
\textbf{Cox-OPD} (ours) & \textbf{41.19} & \textbf{29.30} & $\mathbf{+10.22}$ & \textbf{99.8} \\
\bottomrule
\end{tabular}
\end{table}

\Needspace{8\baselineskip}
\paragraph{Three-teacher distillation with a non-Qwen student}
In the Open-MOPD setting~\citep{gao2026openmopd}, the SmolLM3-3B-MixSFT student
learns from three RL-trained teachers specializing in math, code, and
instruction following. Math scores are avg@16 on AIME24 and AIME25, code
scores are avg@4 on LiveCodeBench v5 and v6, and instruction-following scores
use a single evaluation on IFEval and IFBench. Total averages the six
benchmarks. Cox-OPD improves five of the six scores and raises Total from
32.04 to 32.70, a $2.06\%$ relative gain, while IFBench decreases from 23.67
to 23.54 (Table~\ref{tab:open-mopd}). This extends the multi-teacher comparison
to a non-Qwen student and a third supervision domain.

\begin{table}[!htb]
\centering
\small
\resulttablestyle
\setlength{\tabcolsep}{3pt}
\renewcommand{\arraystretch}{1.06}
\caption{\textbf{Three-teacher distillation with SmolLM3 in the Open-MOPD setting.}
The teacher row combines the domain experts' scores on their respective tasks.
All benchmark scores, Total, and Recovery are percentages. Bold marks the
better distillation result.}
\label{tab:open-mopd}
\begin{tabular}{>{\raggedright\arraybackslash}p{\dimexpr.20\textwidth-2\tabcolsep\relax}*{6}{>{\raggedleft\arraybackslash}p{\dimexpr.095\textwidth-2\tabcolsep\relax}}>{\raggedleft\arraybackslash}p{\dimexpr.09\textwidth-2\tabcolsep\relax}>{\raggedleft\arraybackslash}p{\dimexpr.14\textwidth-2\tabcolsep\relax}}
\toprule
\multirow{2}{*}{\textbf{Method}} & \multicolumn{2}{c}{\textbf{Math}} & \multicolumn{2}{c}{\textbf{Code}}
& \multicolumn{2}{c}{\textbf{Instruction following}} & \multirow{2}{*}{\textbf{Total}} & \multirow{2}{*}{\textbf{Recovery (\%)}} \\
\cmidrule(lr){2-3} \cmidrule(lr){4-5} \cmidrule(lr){6-7}
& AIME24 & AIME25 & LCBv5 & LCBv6 & IFEval & IFBench & & \\
\midrule
Domain teachers & 22.92 & 27.29 & 23.20 & 24.57 & 75.79 & 22.67 & 32.74 & 100.0 \\
Student (MixSFT) & 15.63 & 20.26 & 15.99 & 19.20 & 66.91 & 16.00 & 25.67 & 0.0 \\
Vanilla OPD & 23.33 & 27.50 & 22.75 & 23.29 & 71.72 & \textbf{23.67} & 32.04 & 90.1 \\
\rowcolor{coxhighlight}
\textbf{Cox-OPD} (ours) & \textbf{23.55} & \textbf{28.10} & \textbf{23.45} & \textbf{24.31}
& \textbf{73.24} & 23.54 & \textbf{32.70} & \textbf{99.4} \\
\bottomrule
\end{tabular}
\end{table}
\FloatBarrier
\endgroup

\end{document}